\PassOptionsToPackage{table}{xcolor}
\documentclass[11pt]{article}
\usepackage[preprint]{acl}
\usepackage{times}
\usepackage{latexsym}
\usepackage[T1]{fontenc}
\usepackage[utf8]{inputenc}
\usepackage{microtype}
\usepackage{inconsolata}
\usepackage{graphicx}
\usepackage{amsmath}
\usepackage{amssymb}
\usepackage{booktabs}
\usepackage{array}
\usepackage{longtable}
\usepackage{multirow}
\usepackage{xcolor}
\usepackage{tikz}
\usetikzlibrary{arrows.meta, positioning}

\newcommand{\clef}{Clef-27B}
\newcommand{\flash}{Clef-Flash-9B}
\newcommand{\omni}{Clef-omni-30B-A3B}

\newcommand{\pnLoraFlashWins}{30}
\newcommand{\pnLoraFlashLosses}{3}

\newcommand{\pnFixedHeadGap}{1.6}

\newcommand{\whyCategoryRecoveredAdapted}{80}
\newcommand{\whyCategoryRecoveredZeroShot}{63}

\newcommand{\whyHeadMaxChange}{0.02}

\title{Many Decisions, One Interface: Evaluating and Adapting Multimodal Decision Models for Industrial Classification}

\author{%
Zhengxiang Wang\textsuperscript{1,2}\thanks{Work done during internship at Roblox.} \quad
Shitai Chen\textsuperscript{2} \quad
Mingrui Lyu\textsuperscript{2} \quad
Yi Chen\textsuperscript{3} \quad
Chengkai Liu\textsuperscript{2,4}\footnotemark[1] \\[3pt]
\bfseries
Zichao Li\textsuperscript{2,5}\footnotemark[1] \quad
Bin Wang\textsuperscript{2} \quad
Chengyi Nie\textsuperscript{2} \quad
Chen Wang\textsuperscript{2} \\[3pt]
\bfseries
Phani Harish Wajjala\textsuperscript{2} \quad
Xiaokai Wei\textsuperscript{2} \quad
Mohammad H. Taghavi\textsuperscript{2} \quad
Foad Dabiri\textsuperscript{2} \\[10pt]
\normalsize\mdseries
\textsuperscript{1}Stony Brook University \qquad
\textsuperscript{2}Roblox \qquad
\textsuperscript{3}University of Wisconsin--Madison \\[2pt]
\normalsize\mdseries
\textsuperscript{4}Texas A\&M University \qquad
\textsuperscript{5}McGill University \\[3pt]
\textit{Correspondence:} \texttt{zhengxiang.wang@stonybrook.edu}%
}

\begin{document}
\maketitle

\begin{abstract}
Decision models offer a general-purpose, unified interface for answering natural-language classification schemas, but their industrial quality and cost remain understudied. We present the first systematic evaluation of three open-weight multimodal decision models on 85 private operational tasks across three marketplace surfaces from a game platform. Zero-shot models provide useful coverage, and surface-level adaptation improves at least 80 of 85 tasks for every model. At matched scale, the adapted decision model outperforms the same backbone used as either a frozen probe or a LoRA-trained fixed-head classifier. On one H200, joint inference improves quality and reduces amortized latency by 7--11\(\times\) relative to sequential per-question calls. However, fixed-head classifiers remain within 1.6 points at lower serving cost when the task set is fixed. These results establish decision models as a flexible, high-quality option while revealing the quality--cost trade-off between schema-conditioned and fixed-head classification.
\end{abstract}

\begin{figure}[t!]
    \centering
    \includegraphics[width=\columnwidth]{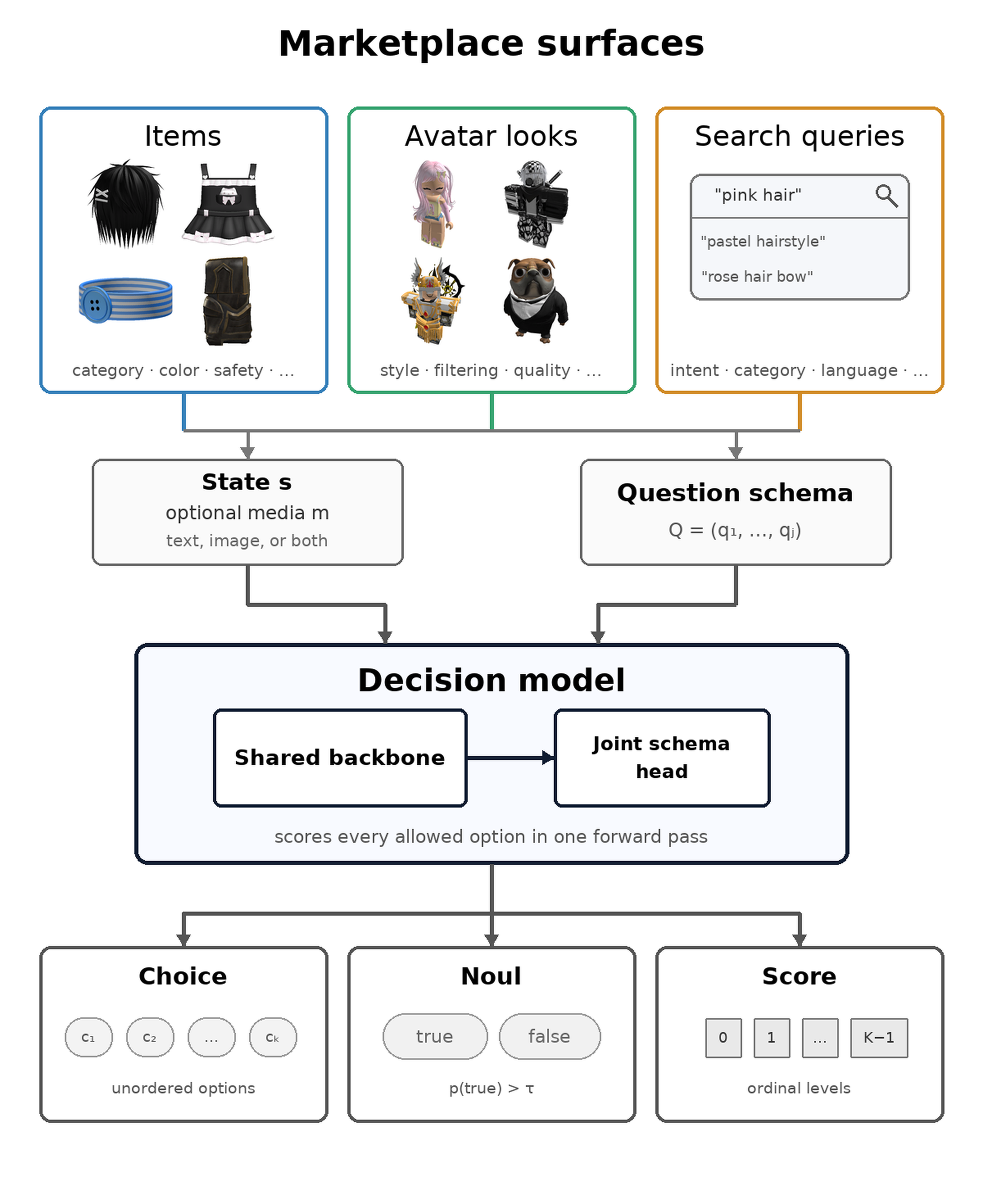}
    \caption{Marketplace surfaces and decision-model interface. A state \(s\), optional media \(m\), and question
    schema \(Q\) feed a shared backbone and joint schema head, which return one distribution per \texttt{Choice},
    \texttt{Noul} or \texttt{Score} question (see Section~\ref{sec:architecture-and-typed-outputs} for definition). For \texttt{Noul}, \(\tau\) is the decision threshold; we use
    \(\tau=0.5\).}
    \label{fig:marketplace-decision-interface}
\end{figure}

\section{Introduction}

Industrial systems repeatedly apply many classifications to the same single- or multimodal input. For example, a three-dimensional avatar marketplace must classify image--text items, full-avatar renders and search queries for taxonomy, attributes, safety, quality and intent, among other things (see Figure~\ref{fig:marketplace-decision-interface}). These requirements evolve with policies, catalogs and user behavior, often before enough labels exist to train a specialist. Serving one classifier or model call per task also fragments the system and repeats input processing. A shared fixed-head classifier avoids this repetition but ties its outputs to the tasks seen during training. This setting calls for a shared interface that provides broad task coverage, useful predictions and efficient inference.

A decision model provides such an interface \citep{almeida2026jev}. For instance, as
Figure~\ref{fig:marketplace-decision-interface} shows, a decision model can receive one marketplace input together
with natural-language descriptions of multiple decisions required on that surface, and return typed probabilities
for all of them in one forward pass. Because these decisions share the same input context, the model processes that
context once. Natural-language task descriptions also allow the same interface to attempt new tasks zero-shot.
Decision models therefore promise both broad task coverage and efficient joint inference.

Recent studies have evaluated decision models mainly on public academic benchmarks
\citep{deusser2026jev,yu2026visualjev,tang2026audit}. Because benchmark examples may occur in model training data,
contamination can inflate apparent zero-shot performance
\citep{sainz-etal-2023-nlp,deng-etal-2024-investigating}. It remains unclear whether these results transfer to
private industrial workloads with evolving task schemas and operational constraints.

To address this gap, we evaluate three open-weight multimodal decision models on 85 private operational tasks
spanning marketplace items, avatar renders, and search queries. We compare zero-shot predictions with generative
backbones and supervised baselines, then study surface-level multi-task adaptation, joint inference, schema
robustness, and cross-surface transfer.

To our knowledge, this is the first systematic evaluation of multimodal decision models on private industrial tasks. On the one hand, our results support the promise of decision models as a general-purpose classification interface that combines broad task coverage, strong predictive quality, and efficient joint inference. Specifically, zero-shot models provide useful coverage, and adaptation improves at least 80 of 85 tasks for every model. At matched scale, the adapted decision model outperforms the same backbone used as either a frozen probe or a LoRA-trained fixed-head classifier. Joint inference also improves quality while reducing amortized latency by 7--11\(\times\). On the other hand, \emph{our comparison with fixed-head classifiers exposes a previously underexamined practical limit}: when the task set is fixed, they remain within \pnFixedHeadGap{} points while reducing batch-size-one latency by factors of 2.9--8.6. Together, these results establish decision models as a flexible, high-quality option while identifying when simpler fixed-head classifiers remain attractive.

\begin{table*}[t!]
    \centering
    \begingroup
    \footnotesize
    \definecolor{tableheader}{HTML}{334E68}
    \definecolor{tablestripe}{HTML}{EEF3F8}
    \definecolor{tableaccent}{HTML}{1F5A8A}
    \newcommand{\tablehead}[1]{\textcolor{white}{\textbf{#1}}}
    \setlength{\tabcolsep}{6pt}
    \renewcommand{\arraystretch}{1.18}
    \begin{tabular*}{\linewidth}{@{\extracolsep{\fill}}@{}lllcrr@{}}
    \toprule
    \rowcolor{tableheader}
    \tablehead{Surface} & \tablehead{Represents} & \tablehead{Input} & \tablehead{Questions (c / n / s)} &
    \tablehead{Train / val} & \tablehead{Test} \\
    \midrule
    \textcolor{tableaccent}{\textbf{Items}} & Individual marketplace items & thumbnail + title & 34 (5 / 28 / 1) &
    45,000 / 5,000 & 10,000 \\
    \rowcolor{tablestripe}
    \textcolor{tableaccent}{\textbf{Looks}} & Complete avatar outfits & full-avatar render & 7 (3 / 1 / 3) &
    23,050 / 5,000 & 10,000 \\
    \textcolor{tableaccent}{\textbf{Queries}} & Shopper search queries & query text & 44 (3 / 41 / 0) &
    45,000 / 5,000 & 10,000 \\
    \bottomrule
    \end{tabular*}
    \endgroup
    \caption{The three evaluation surfaces. Question counts are ordered as
    \texttt{choice}/\texttt{noul}/\texttt{score}.}
    \label{tab:data}
    \end{table*}
    
\section{Decision Models and Joint Inference}
\label{sec:decision-models}

This section defines the decision-model interface, contrasts it with fixed-head and generative alternatives, and formalizes how joint inference amortizes shared input processing.

\subsection{Architecture and typed outputs~\label{sec:architecture-and-typed-outputs}}

The decision models studied here augment a generative backbone \(B_\phi\) with a joint schema head \(G_\psi\).
The model input is \(x=(s,m,Q)\), comprising a state \(s\), optional media \(m\), and a schema
\(Q=(q_1,\ldots,q_J)\). Each question \(q_j\) specifies instructions, a type and an option sequence
\(C_j=(c_{j1},\ldots,c_{jK_j})\). The backbone encodes the complete input once into shared hidden states
\(\mathbf{H}=B_\phi(\operatorname{ser}(s,Q),m)\). In a single forward pass, the head returns
\(\mathbf{z}_j=G_\psi(\mathbf{H},Q)_j=(z_{j1},\ldots,z_{jK_j})\), one logit per option, for each question \(q_j\).
The logits define a separate normalized answer distribution for each question:
\begin{equation}
  p(y_j=c_{jk}\mid x)=\frac{\exp z_{jk}}{\sum_{\ell=1}^{K_j}\exp z_{j\ell}}.
  \label{eq:decision-model}
\end{equation}
The interface supports three output types:

\paragraph{Choice.} An unordered \(K_j\)-way decision, such as category or language; the prediction is
\(\hat y_j=\arg\max_k p(y_j=c_{jk}\mid x)\).
\paragraph{Noul.} A binary true/false decision. We report \(p(\text{true}\mid x)\) and predict true when
\(p(\text{true}\mid x)>\tau\); we use \(\tau=0.5\).
\paragraph{Score.} An ordinal decision over levels \(0,\ldots,K_j-1\); we report its distribution and expected value.


\subsection{Structural efficiency and amortization}

A generative backbone can also receive the complete schema in one prompt, but it must decode and parse a serialized
answer. Let \(C_B(s,m,Q)\) denote one backbone forward pass, \(C_D(L)\) the cost of autoregressively decoding
\(L\) tokens, and \(C_H(Q)\) the cost of the decision head. Over \(N\) inputs:
\begin{equation}
\begin{aligned}
  T_{\mathrm{gen\text{-}joint}} &= N\left[C_B(s,m,Q)+C_D(L_Q)\right],\\
  T_{\mathrm{decision}} &= N\left[C_B(s,m,Q)+C_H(Q)\right].
\end{aligned}
\end{equation}

The decision model architecture therefore replaces sequential answer decoding with a non-autoregressive schema head.

Joint inference also amortizes repeated input processing within the decision model. Let \(C_s\) denote the shared
cost of processing the state and media, \(C_{q_j}\) the marginal cost of question \(q_j\), and \(C_I(Q)\) the
additional interaction cost of answering the schema jointly. Producing all \(J\) answers separately or jointly
costs
\begin{equation}
\begin{aligned}
  T_{\mathrm{sep}}(Q) &= JC_s+\sum_{j=1}^{J}C_{q_j},\\
  T_{\mathrm{joint}}(Q) &= C_s+\sum_{j=1}^{J}C_{q_j}+C_I(Q).
\end{aligned}
\label{eq:amortization}
\end{equation}
Because both strategies return the same \(J\) answers, their total-cost ratio
\(A(Q)=T_{\mathrm{sep}}(Q)/T_{\mathrm{joint}}(Q)\) is also their amortized per-answer ratio. When shared input
processing dominates and \(C_I(Q)\) is small, \(A(Q)\) approaches \(J\). When question processing dominates,
it approaches one; a large interaction cost reduces the gain. Section~\ref{sec:deploy} measures this realized
amortization and tests whether joint inference preserves predictive quality.

\section{Experimental Setup}
\label{sec:data}

This section describes our experimental setup.

\begin{figure*}[t]
    \centering
    \includegraphics[width=\textwidth]{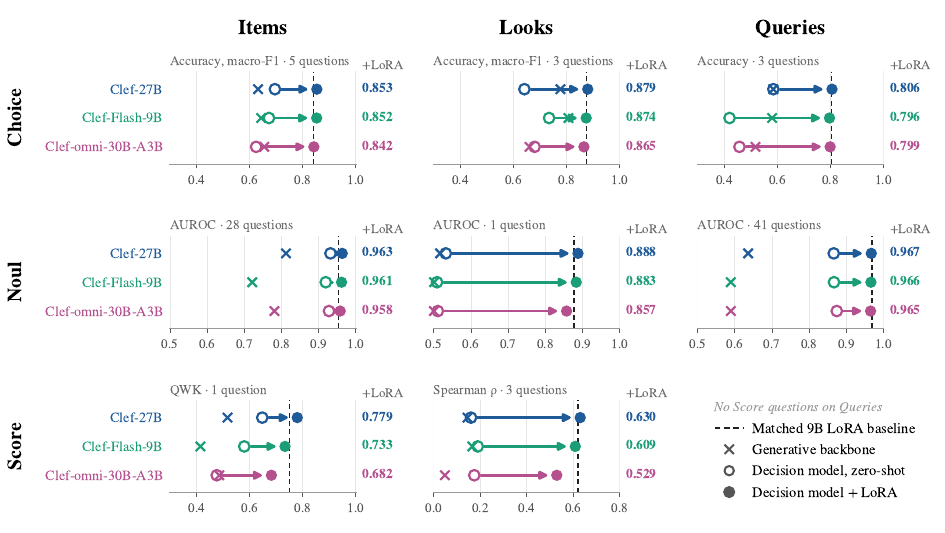}
    \caption{Median score over the questions of each surface and question type: generative backbone (\(\times\)),
    zero-shot decision model (\(\circ\)) and LoRA-adapted decision model (\(\bullet\)), with the
    matched 9B LoRA fixed-head baseline (\flash{}'s Qwen3.5-9B backbone) as a dashed line. Metrics are accuracy for
    \texttt{Choice}, except macro-F1 for item title action and look warning (included in the \texttt{Choice}
    medians); QWK for the item \texttt{Score} question (title severity); AUROC for \texttt{Noul}; and Spearman
    \(\rho\) for look \texttt{Score}. See Appendix Table~\ref{tab:all-questions} for per-task results.}
    \label{fig:results}
\end{figure*}

\subsection{Data}

We evaluate 85 private operational classification tasks across three marketplace surfaces from a game platform:
image--text items, avatar renders and search queries. The tasks cover taxonomy, attributes, safety, quality and
intent. Table~\ref{tab:data} summarizes their output types and split sizes,
Figure~\ref{fig:marketplace-decision-interface} shows representative inputs, and
Appendix~\ref{app:inputs} provides the schemas.

Labels come from existing operational annotation datasets and follow task-specific guidelines developed and reviewed
by domain experts for production use. We include only labels that passed each dataset's existing quality-control
process.

For each surface, we construct mutually disjoint training, validation and test sets, with 10,000 examples in each test set. We retain the label distributions encountered in practice rather than rebalance the evaluation data. Among the 70 binary \texttt{Noul} questions, 23 have fewer than 200 positive test examples, reflecting the rare-label conditions that deployment must handle.

\subsection{Primary metrics}

We choose the following five task-appropriate metrics to reflect industrial decision requirements rather than apply one metric
uniformly. (1) \textbf{Accuracy.} We use accuracy for
nominal \texttt{Choice} questions, except the two imbalanced policy tasks below. (2) \textbf{Macro-F1.} We use macro-F1
over all schema options for item title action and look warning. (3) \textbf{Quadratic weighted kappa.} We use QWK for
the ordered levels of item title severity. (4) \textbf{AUROC.} We use AUROC for all binary \texttt{Noul} questions,
which commonly have imbalanced labels. (5) \textbf{Spearman correlation.} We use Spearman correlation for the three
\texttt{Score} questions from the Looks surface, whose targets are mean human ratings.

\subsection{Models and adaptation}

We select three open-weight multimodal decision models licensed for commercial use, reflecting the practical
requirements of industrial deployment: \clef{}, \flash{} and \omni{}
\citep{cloudflare2026clef,cloudflare2026clefomni,cloudflare2026modelcards}. Their respective backbones are
Qwen3.8-27B \citep{qwen2026qwen38}, Qwen3.5-9B \citep{qwen2026qwen35} and
Qwen3-Omni-30B-A3B-Instruct \citep{qwen2025omni}, covering a large dense model, a compact dense model and a
multimodal mixture-of-experts model. All three provide the state--questions interface and joint schema head described
in Section~\ref{sec:decision-models}. Other decision models are excluded because they fail at least one of four requirements: open weights, commercial-use licensing, image input, and joint-schema inference. We provide the full model screening in Appendix~\ref{app:model-selection}.

\paragraph{Adaptation.}
For each decision model, we train one LoRA adapter per surface \citep{hu2022lora}, not one adapter per question: every training example presents the
complete schema (34 item, 7 look or 44 query questions), so one forward pass supervises all available tasks. We
select the checkpoint with the lowest validation loss. See
Appendix~\ref{app:inference-finetuning} for the training setup.



\subsection{Baselines}

We use two complementary baseline families and report broader explorations in
Appendix~\ref{app:baselines}. They provide interpretable controls: the corresponding generative backbones measure
the combined value of decision-model post-training and the joint head in the zero-shot setting, while
matched-backbone classifiers provide a strong supervised comparison without changing backbone architecture or scale.

\paragraph{Generative backbones.}
For each decision model, we evaluate its underlying generative backbone without decision-model post-training or the
joint head. It receives the same state, media and complete question schema, then greedily generates all answers as
one JSON object (Appendix~\ref{app:backbone-prompts}). This keeps the backbone and model scale fixed while using its
native generative interface.

\paragraph{Matched-backbone classifiers.}
For supervised comparison, we use Qwen3.5-9B, the compact dense backbone of \flash{} and the most
deployment-relevant backbone in our model set. We fit frozen per-question probes on mean-pooled features and train a
LoRA classifier with fixed per-question heads, using the same labels and splits as decision-model adaptation. Both
omit the schema, and the fixed-head model returns all answers in one pass. This matched design measures the combined
contribution of decision-model post-training and the schema-conditioned joint head.

\section{Results}
\label{sec:results}

This section evaluates the predictive quality of the decision models we examine. Figure~\ref{fig:results} summarizes
all 85 tasks by surface and question type, while Appendix Table~\ref{tab:all-questions} reports per-task results.
Overall, decision models provide useful zero-shot coverage, improve broadly after surface-level adaptation, and often
outperform the LoRA fixed-head baseline, with remaining weaknesses concentrated in rare labels.

\begin{figure}[t]
    \centering
    \includegraphics[width=\columnwidth]{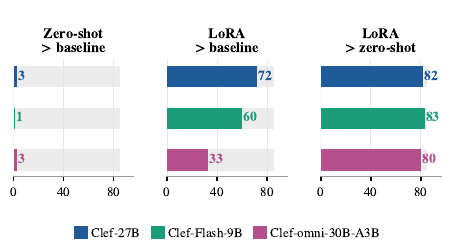}
    \caption{Questions, of 85, on which zero-shot (left) or adapted (middle) exceeds the matched 9B LoRA fixed-head
    baseline, or adapted exceeds zero-shot (right), based on the primary metric results.}
    \label{fig:adaptation-summary}
\end{figure}

\paragraph{Zero-shot decision models provide useful predictions without task-specific adaptation.}
They achieve higher AUROC than their generative backbones on all 70 \texttt{Noul} tasks, partly because decision
heads return probabilities while backbones return hard labels (Appendix~\ref{app:probability-outputs}). Zero-shot performance is especially weak on looks: AUROC is only 0.51--0.53 on one binary task (Figure~\ref{fig:results}, middle), barely above random ranking. 
Zero-shot predictions therefore provide a useful cold start, but not consistently production-ready quality.

\paragraph{Surface-level multi-task adaptation produces consistent gains.}
Training one LoRA adapter across all tasks on each surface improves 82,
83 and 80 of the 85 tasks for \clef{}, \flash{} and \omni{}, respectively (Figure~\ref{fig:adaptation-summary} right). Because one adapter learns every task on
a surface, these gains show that multi-task adaptation can improve broad coverage without maintaining one model per
decision.

\paragraph{Adapted decision models outperform adapted backbones.} Figure~\ref{fig:adaptation-summary} shows that adapted \clef{}, \flash{} and \omni{} exceed the 9B LoRA fixed-head
baseline on 72, 60 and 33 tasks by point estimate, respectively. The comparison is backbone-matched for \flash{}:
both systems use Qwen3.5-9B with the same labels and splits, but the fixed-head model omits the schema. Paired tests
support the same direction: \flash{} is significantly better on \pnLoraFlashWins{} tasks and worse only on
\pnLoraFlashLosses{} (Appendix Table~\ref{tab:baselines-summary}). This establishes the combined advantage of
decision-model post-training, schema input and the joint head over LoRA adaptation of the backbone.

\paragraph{The remaining weaknesses concentrate in rare labels.}
We perform error analyses on tasks that remain weak after adaptation. Failures cluster in rare positive classes:
seven of the nine \flash{} tasks without a significant adaptation gain contain only 6--41 positives among 10,000
test examples. Ranking quality often remains high, but adapted models miss every positive look-warning example at
the default threshold. Validation-set thresholding improves F1 on 22 of 70 fitted tasks, indicating that limited
positive supervision and calibration account for part of the remaining gap
(Appendix~\ref{app:rare-label-thresholds}).


\section{Deployment Studies}
\label{sec:deploy}

We next examine how the predictive gains of decision models translate into deployment choices. We selectively conduct four
follow-up studies on joint inference, schema robustness, adapter transfer and fixed-head alternatives, using a fixed subset of 2000 random examples per surface to save costs. Together, results show that complete-schema inference improves quality and reduces amortized latency, while predictions remain robust to the tested schema changes and retain much of their off-surface capability. However, when the task set is fixed, fine-tuned fixed-head classifiers achieve similar quality at significantly lower latency.

\begin{figure}[t]
    \centering
    \includegraphics[width=\columnwidth]{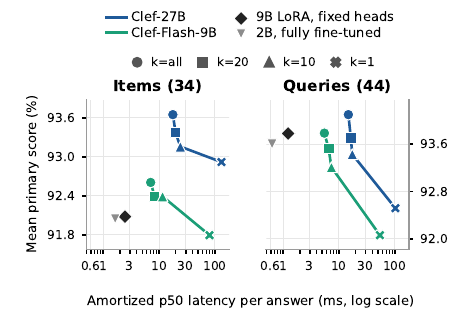}
    \caption{Mean primary score versus amortized batch-size-one p50 latency on one H200 as the maximum number of questions per pass \(k\) grows. \(\blacklozenge\)/\(\blacktriangledown\): matched 9B LoRA/fine-tuned 2B fixed-head classifiers,
    which answer all tasks in one pass without the schema.}
    \label{fig:joint-inference}
\end{figure}

\paragraph{Joint inference improves both efficiency and predictive quality.}
We vary the maximum questions per pass for adapted \clef{} and \flash{}, on two surfaces that have more than 20 questions (excluding Looks), holding everything else fixed. Relative to sequential one-question calls, complete-schema inference reduces amortized latency by 7--11\(\times\) and increases mean primary score (Figure~\ref{fig:joint-inference}). The quality gain is not merely a by-product of shared computation: adding the
\texttt{category} question alone recovers \whyCategoryRecoveredAdapted\% of the one-question loss on query asset types (see Appendix~\ref{app:why-joint} for discussion). Joint inference therefore both amortizes shared input processing and allows related questions to clarify one
another's labels.

\begin{table}[t]
\centering
\footnotesize
\setlength{\tabcolsep}{6pt}
\begin{tabular}{@{}lrr@{}}
\toprule
Surface & Question order & Wording \\
\midrule
Items & 99.32 & 99.38 \\
Looks & 99.03 & 99.65 \\
Queries & 99.01 & 100.00 \\
\bottomrule
\end{tabular}
\caption{Mean answer agreement (\%) under question-order and wording perturbations for adapted \flash{} on 2,000
test examples per surface. Order averages all pairs of the production and four random orders; wording uses two
questions per surface and three paraphrases each. Per-question results are in Appendix
Table~\ref{tab:order-wording}.}
\label{tab:schema-robustness}
\end{table}

\paragraph{Predictions remain stable under the tested schema perturbations.}
We evaluate adapted \flash{} under the production question order, four random orders and paraphrases of six random
questions, two per surface. Mean answer agreement remains 99.0--99.3\% across orders and 98.5--100\% under paraphrasing
(Table~\ref{tab:schema-robustness}). The main exception is the 11-way query category task, whose agreement falls to
90.0\% in the worst order pair. These results support a fixed, versioned question order, while suggesting that
modest wording changes are lower risk (Appendix Table~\ref{tab:order-wording}).

\begin{figure}[t]
\centering
\includegraphics[width=\columnwidth]{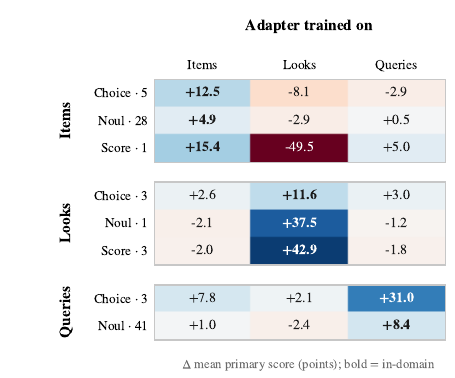}
\caption{Change in \flash{} mean primary score (points) by target question type and adapter surface. Bold cells are
in-domain.}
\label{fig:cross-surface}
\end{figure}

\paragraph{Surface adapters largely preserve off-surface capability.}
We apply each surface-specific adapter to the two surfaces it never observed during adaptation.
Figure~\ref{fig:cross-surface} shows that \flash{}'s average off-surface changes are modest relative to its
in-domain gains, although individual task types can degrade sharply. The other decision models show the same
aggregate pattern (Appendix Table~\ref{tab:cross-surface}). Surface adaptation therefore does not broadly erase
zero-shot capability, but mixed transfer still favors routing each surface to its own adapter.

\paragraph{Fixed heads lower cost when the task set is fixed.}
Finally, we compare the adapted decision models with a matched 9B LoRA fixed-head classifier and a fully fine-tuned
2B classifier on the same examples and hardware; all systems return the complete task set in one pass. Across the two workloads, the strongest fixed-head classifier remains within \pnFixedHeadGap{} points of the best
decision model. Relative to adapted \flash{}, the fixed-head models reduce batch-size-one latency by
2.9--8.6\(\times\) (Figure~\ref{fig:joint-inference}; Appendix Table~\ref{tab:deployment-references}). Fixed heads process shorter, schema-free inputs, but adding a task requires a new head and retraining. Decision models thus offer greater flexibility, while fixed heads remain the lower-cost choice for a stable task inventory.

\section{Related Work}

\paragraph{Typed decision interfaces and evaluation.}
Recent work separates classification from text generation through typed decision interfaces, including Jev,
OpenJev and Clef \citep{almeida2026jev,openjev2026modelcard,cloudflare2026clef}. Sharing context across questions can
substantially reduce inference cost \citep{yu2026visualjev}, but early audits find more consistent efficiency gains
than accuracy gains \citep{tang2026audit}. Existing evaluations rely largely on public benchmarks, where
contamination is difficult to exclude, and on generative baselines \citep{deusser2026jev,sainz-etal-2023-nlp,deng-etal-2024-investigating}. We instead evaluate private tasks against
supervised baselines. 

\paragraph{Industrial adaptation and joint inference.}
Industrial systems require large-scale repeated classifications, including content moderation, product attributes
and query understanding \citep{wang-etal-2025-filter,zou-etal-2024-eiven,yuan-etal-2025-semi}. LLM supervision and
LoRA make domain adaptation more economical \citep{hsieh-etal-2023-distilling,hu2022lora,biderman2024lora}, while joint prompting amortizes inference but can reduce quality when
tasks are mixed
\citep{cheng-etal-2023-batch,son-etal-2024-multi-task,wang-etal-2025-exploring}.
Our experiments test whether a non-generative joint head preserves quality on heterogeneous marketplace decisions.

\section{Conclusion}

We presented the first systematic evaluation of multimodal decision models on 85 private industrial decisions across three marketplace surfaces.
Decision models provide useful zero-shot coverage, become consistently strong after adaptation, and improve both
quality and efficiency through joint inference. Adapting the decision interface also outperforms adapting its
backbone alone, although fixed-head classifiers approach the same quality at substantially lower latency. In
practice, decision models are preferable when task schemas evolve, while fixed-head classifiers are the better
choice for stable, latency-sensitive workloads.
\section*{Limitations}

\paragraph{Model and task scope.}
Our goal is to evaluate a deployable decision-model interface rather than rank every available model. Requiring open
weights, commercial use, image input and joint-schema inference leaves three models from the Clef family, but they
span compact and large dense backbones and a mixture-of-experts backbone, and the main findings are consistent across
them. The 85 tasks come from one marketplace but cover three distinct surfaces and modalities. The private labels
reduce benchmark-contamination risk; although the raw data cannot be released, we provide the schemas, prompts,
hyperparameters and complete aggregate results.

\paragraph{What the comparisons identify.}
The matched 9B comparison deliberately holds backbone scale, labels and splits fixed while changing decision-model
post-training, schema input and output head. It therefore measures the combined value of the deployed decision-model
interface, which is the claim we make, rather than attributing the gain to any single component. The 2B classifier is
included as an operational quality--cost reference, not an architecture-isolated control.

\paragraph{Deployment scope.}
The joint-inference experiment varies question grouping while holding the checkpoint, examples and hardware fixed,
so it provides a controlled comparison within the current implementation. Concurrent or dynamically batched
one-question serving could change the magnitude of the latency gain. The fixed-head comparison describes the
quality--cost frontier of the tested systems, while generative latency is only an operational reference because it
uses a different serving stack. The schema and transfer studies cover the available orders, paraphrases and
surfaces; they support versioned schemas and surface-specific routing rather than a universal robustness guarantee.

\paragraph{Mechanistic scope.}
The evidence that related questions clarify one another's labels comes from \flash{} and one query question family
(Appendix~\ref{app:why-joint}). This supports the proposed explanation for the observed quality gain but is not
required for the controlled joint-inference result; identifying the corresponding delimiting questions for item
tasks remains open.
\section*{Ethics Statement}

This study uses existing private marketplace data for offline evaluation and introduces no new user-facing
experiment. Model predictions are not used to moderate, rank or otherwise affect users or creators. We report only
aggregate results and do not release raw search queries, item titles or user identifiers. Because operational labels
may reflect platform policies and annotator judgments, any deployment should separately assess bias and error costs,
particularly for safety-sensitive tasks.

The policy-oriented title and warning tasks encode platform-specific ranking and moderation judgments rather than
objective properties of content or communities. In particular, the \texttt{title\_sensitive} label denotes routing for additional contextual review; it must not be interpreted as treating political, religious or ethnic identities as inherently harmful. Errors on these tasks could disproportionately affect creators or communities, and the
aggregate results reported here do not establish subgroup fairness. Any deployment would require policy and
stakeholder review, subgroup error analysis, calibrated thresholds, human review for consequential actions and
ongoing monitoring for disparate impact.

\bibliography{references}

\appendix

\section{Additional Experimental Details}
\label{app:details}

\subsection{Adaptation details}
\label{app:inference-finetuning}

Table~\ref{tab:finetune-details} gives the adaptation settings.

\begin{table}[t]
\centering
\footnotesize
\begingroup
\renewcommand{\arraystretch}{1.08}
\setlength{\tabcolsep}{4pt}
\begin{tabular}{@{}p{1.7cm}p{5.2cm}@{}}
\toprule
Setting & Value \\
\midrule
Trainable modules &
LoRA adapters on text-decoder linear layers (\clef{}, \flash{}) or attention projections (\omni{}), plus the joint
head; all other parameters are frozen. \\
LoRA & Rank 64, alpha 128, dropout 0.05. \\
Objective & Cross-entropy with 0.05 label smoothing plus a Brier term; missing answers contribute no loss. \\
Optimizer & AdamW, no weight decay; \(10^{-4}\) (LoRA), \(5\times10^{-5}\) (head); 3\% linear warm-up, cosine
decay to zero; gradient-norm clipping 1.0. \\
Batch & Global batch 32; fixed example order with seed 20261016. \\
Schedule & One epoch, four validation checkpoints; select the lowest validation loss. \\
Input limits & 16,384 tokens (\clef{}: 12,288); release-default image processing. \\
\bottomrule
\end{tabular}
\endgroup
\caption{Adaptation hyperparameters.}
\label{tab:finetune-details}
\end{table}

\subsection{Cross-surface zero-shot transfer after adaptation}
\label{app:cross-surface}

Table~\ref{tab:cross-surface} reports unweighted means without confidence intervals; off-surface cells use questions
and examples unseen by the adapter.

\begin{table*}[t]
\centering
\small
\begin{tabular}{@{}llccc@{}}
\toprule
Model & Adapter & Items (34) & Looks (7) & Queries (44) \\
\midrule
\clef{} & none & 0.868 & 0.359 & 0.851 \\
 & items & \textit{+6.4} & +4.2 & +0.6 \\
 & looks & -3.6 & \textit{+32.4} & -1.0 \\
 & queries & -0.4 & +1.4 & \textit{+9.5} \\
\midrule
\flash{} & none & 0.858 & 0.388 & 0.842 \\
 & items & \textit{+6.4} & -0.0 & +1.5 \\
 & looks & -5.0 & \textit{+28.7} & -2.1 \\
 & queries & +0.1 & +0.3 & \textit{+10.0} \\
\midrule
\omni{} & none & 0.859 & 0.398 & 0.843 \\
 & items & \textit{+5.5} & +2.5 & +0.3 \\
 & looks & -4.1 & \textit{+23.4} & -2.3 \\
 & queries & -1.1 & +2.0 & \textit{+9.2} \\
\bottomrule
\end{tabular}
\caption{Cross-surface transfer after single-surface adaptation. ``None'' is the unadapted mean score; other rows are point changes. Italic cells are in-domain; others are off-surface.}
\label{tab:cross-surface}
\end{table*}

\subsection{Metrics, baselines and uncertainty}

\paragraph{Probability outputs and AUROC.}
\label{app:probability-outputs}
Decision models and the supervised baselines expose \(p(\mathrm{true}\mid x)\), so their AUROC uses a continuous
score. Generative backbones instead return a true/false label, which we map to 1/0; their AUROC therefore cannot rank
examples assigned the same answer. AUROC differences therefore include the value of probability outputs; hard-answer
metrics do not have this asymmetry.
\subsection{Follow-up experiments}
\label{app:followups}

\paragraph{Sample.} Each follow-up uses the same weighted 2,000-example test sample per surface; threshold selection
uses a separate sample of the same size. We top up rare classes to 30 examples when possible, fill the sample by
stratifying on item category, look style gender or query category, and weight each row by its sampling rate. Paired
intervals use 1,000 bootstrap resamples.

\paragraph{Timing.} Question-count and operational-reference runs use one H200; order, wording and threshold runs
use A100-80GB GPUs. PyTorch forward time is CUDA-synchronized and includes collation. Batch size is 8 for item
models and \clef{} queries, and 16 for \flash{} queries; batch-size-one latency includes input encoding after five
warm-up examples.

\begin{table}[t]
\centering
\footnotesize
\setlength{\tabcolsep}{2.5pt}
\begin{tabular}{@{}lrrrrr@{}}
\toprule
Question order & Rerun & Orders & Min & Range & Sig. \\
\midrule
Items & 100.0 & 99.32 & 94.8 & 1.2 & 15/136 \\
Looks & 100.0 & 99.03 & 96.3 & 0.7 & 0/28 \\
Queries & 100.0 & 99.01 & 90.0 & 3.3 & 47/176 \\
\bottomrule
\end{tabular}
\vspace{4pt}

\begin{tabular}{@{}llrrrr@{}}
\toprule
Wording & Question & Agree & $|\Delta\mathrm{F1}|$ & Sig. & Others \\
\midrule
Items & material: fabric & 98.5--99.2 & 0.004 & 0/3 & 99.9 \\
 & style: realistic & 99.7--99.9 & 0.033 & 0/3 & 99.9 \\
Looks & style gender & 99.7--99.9 & 0.013 & 0/3 & 99.7 \\
 & filter reason & 99.0--100.0 & 0.006 & 0/3 & 99.6 \\
Queries & price constraint & 100.0 & 0.000 & 0/3 & 99.8 \\
 & at: full masks & 100.0 & 0.009 & 0/3 & 99.8 \\
\bottomrule
\end{tabular}
\caption{Schema perturbations for adapted \flash{}. \textbf{Rerun}/\textbf{Orders}/\textbf{Min}: answer agreement; \textbf{Range}: largest score range; \textbf{Sig.}: significant changes. Wording rows give target agreement, maximum absolute F1 change and minimum agreement of other questions.}
\label{tab:order-wording}
\end{table}

\subsubsection{Why joint inference improves quality}
\label{app:why-joint}

Questions can delimit one another's labels: for example, the query \texttt{category} question assigns each asset
type to a category, resolving boundaries left implicit when an asset-type question is asked alone.

\begin{table}[t]
\centering
\footnotesize
\setlength{\tabcolsep}{2.5pt}
\begin{tabular}{@{}lrrrrr@{}}
\toprule
& & \multicolumn{2}{c}{Adapted} & \multicolumn{2}{c}{Zero-shot} \\
\cmidrule(lr){3-4}\cmidrule(l){5-6}
Companions & $k$ & $\Delta$ & $-$/$+$ & $\Delta$ & $-$/$+$ \\
\midrule
none (alone) & 1 & $-1.63$ & 22/0 & $-4.59$ & 17/2 \\
\texttt{search\_intent} & 2 & $-0.92$ & 16/0 & $-2.63$ & 15/1 \\
\texttt{category} & 2 & $-0.33$ & 9/0 & $-1.68$ & 11/1 \\
10 asset siblings & 11 & $-1.31$ & 22/0 & --- & --- \\
10 siblings + \texttt{category} & 12 & $-0.27$ & 6/0 & --- & --- \\
10 non-asset & 11 & $-0.87$ & 17/0 & --- & --- \\
all 33 asset types & 33 & $-0.72$ & 14/0 & $-1.02$ & 11/2 \\
all 33 + \texttt{category} & 34 & $-0.08$ & 2/2 & $+0.23$ & 4/5 \\
all but \texttt{category} & 43 & $-0.18$ & 6/0 & $-0.18$ & 7/7 \\
\bottomrule
\end{tabular}
\caption{\flash{} on 33 query asset-type questions with different companions. $k$: questions per pass; $\Delta$: mean score change from the complete schema; $-$/$+$: significant losses/gains. Siblings are a random third of asset types; non-asset excludes \texttt{category}; ---: not scored.}
\label{tab:why-joint}
\end{table}

Pairing each of the 33 asset-type questions with \texttt{category} recovers
\whyCategoryRecoveredAdapted\% of the adapted model's one-question loss and
\whyCategoryRecoveredZeroShot\% zero-shot; unrelated companions do not (Table~\ref{tab:why-joint}). Applying the
joint head separately to each field changes the mean score by at most \whyHeadMaxChange{} points, showing that the
gain arises in backbone states rather than cross-field head attention. These tests cover \flash{} and one delimiting
question family; grouped schemas should include their delimiting questions before the fields they delimit.

\subsubsection{Rare labels and thresholding}
\label{app:rare-label-thresholds}

\begin{table}[t]
\centering
\footnotesize
\setlength{\tabcolsep}{2.5pt}
\begin{tabular}{@{}lrrrrl@{}}
\toprule
Surface & Fitted & F1@0.5 & Tuned & $+$/$-$ & Revived \\
\midrule
Items & 28/28 & 0.659 & 0.691 & 8/1 & --- \\
Looks & 2/2 & 0.265 & 0.323 & 1/0 & \texttt{warning} \\
Queries & 40/41 & 0.533 & 0.599 & 13/0 & \texttt{at\_full\_masks} \\
\bottomrule
\end{tabular}
\caption{Validation-tuned thresholds for adapted \flash{} true/false questions and the binary look warning. $+$/$-$: significant F1 gains/losses; \textbf{Revived}: no positives at 0.5 but some after tuning.}
\label{tab:thresholds}
\end{table}

Table~\ref{tab:policy-classes} gives per-class results for the three policy tasks. Validation-set thresholding
improves F1 significantly on 22 of 70 fitted questions, with one loss, and raises \emph{at: full masks} from no
positive predictions to F1 0.274 (Table~\ref{tab:thresholds}). The evaluation does not separate limited positive
supervision from intrinsically difficult distinctions.

\subsection{Operational quality--efficiency references}
\label{app:deployment-references}

Table~\ref{tab:deployment-references} reports every timed system on the shared sample. Decision and fixed-head rows
use PyTorch; generative rows use vLLM, so their latency is only an operational reference and GPU throughput is not
compared across stacks. The 9B baseline is timed with merged LoRA weights; the 2B training run did not save weights,
so its dense forward cost is timed with the base checkpoint and untrained heads.

\begin{table}[!t]
\centering
\footnotesize
\setlength{\tabcolsep}{3pt}
\begin{tabular}{@{}lrrr@{}}
\toprule
\textbf{System} & \textbf{Score} & \shortstack[r]{\textbf{p50}\\\textbf{(ms)}} & \shortstack[r]{\textbf{GPU ms}\\\textbf{/ answer}} \\
\midrule
\multicolumn{4}{@{}l}{\textit{Items (34 questions)}} \\
\clef{}, adapted & 93.7 & 601 & 21.6 \\
\flash{}, adapted & 92.6 & 241 & 7.40 \\
\addlinespace[2pt]
Qwen3.5-9B LoRA, fixed heads$^\dagger$ & 92.1 & 84 & 0.41 \\
Qwen3-VL-2B, fine-tuned$^\dagger$ & 92.0 & 56 & 0.28 \\
\addlinespace[2pt]
\flash{}, zero-shot & 86.1 & -- & -- \\
Qwen3.8-27B, generative$^\ddagger$ & 77.3 & 5{,}619 & n.c. \\
Qwen3.5-9B, generative$^\ddagger$ & 71.7 & 1{,}963 & n.c. \\
\midrule
\multicolumn{4}{@{}l}{\textit{Queries (44 questions)}} \\
\clef{}, adapted & 94.1 & 649 & 17.2 \\
\flash{}, adapted & 93.8 & 242 & 6.61 \\
\addlinespace[2pt]
Qwen3.5-9B LoRA, fixed heads$^\dagger$ & 93.8 & 54 & 0.16 \\
Qwen3-VL-2B, fine-tuned$^\dagger$ & 93.6 & 28 & 0.091 \\
\addlinespace[2pt]
\flash{}, zero-shot & 83.2 & -- & -- \\
Qwen3.8-27B, generative$^\ddagger$ & 65.5 & 6{,}506 & n.c. \\
Qwen3.5-9B, generative$^\ddagger$ & 63.7 & 2{,}327 & n.c. \\
\bottomrule
\end{tabular}
\caption{Quality--efficiency references on the shared 2,000-example sample, one H200 per system. \textbf{Score}: mean primary score; \textbf{p50}: batch-size-one end-to-end latency at concurrency 1; \textbf{GPU ms / answer}: batched PyTorch forward cost. n.c.: not comparable across serving stacks. $^\dagger$Fixed heads without the schema; $^\ddagger$autoregressive joint-schema generation; --: not timed.}
\label{tab:deployment-references}
\end{table}

\begin{table*}[t]
\centering
\footnotesize
\setlength{\tabcolsep}{3pt}
\begin{tabular}{@{}llrrrrrrrrrrrrr@{}}
\toprule
 & & & \multicolumn{3}{c}{\textbf{\flash{} Z}} & \multicolumn{3}{c}{\textbf{\flash{} +}} & \multicolumn{3}{c}{\textbf{9B LoRA}} & \multicolumn{3}{c}{\textbf{2B fine-tuned}} \\
\cmidrule(lr){4-6} \cmidrule(lr){7-9} \cmidrule(lr){10-12} \cmidrule(lr){13-15}
\textbf{Task} & \textbf{Class} & \textbf{Support} & P & R & F1 & P & R & F1 & P & R & F1 & P & R & F1 \\
\midrule
title action & allow & 9,925 & 1.00 & 1.00 & 1.00 & 1.00 & 1.00 & 1.00 & 1.00 & 1.00 & 1.00 & 1.00 & 1.00 & 1.00 \\
 & downrank & 74 & 0.60 & 0.55 & 0.58 & 0.69 & 0.82 & 0.75 & 0.68 & 0.85 & 0.76 & 0.72 & 0.78 & 0.75 \\
 & filter & 0 & 0.00 & 0.00 & 0.00 & 0.00 & 0.00 & 0.00 & 0.00 & 0.00 & 0.00 & 0.00 & 0.00 & 0.00 \\
 & needs review & 1 & 0.00 & 0.00 & 0.00 & 0.00 & 0.00 & 0.00 & 0.00 & 0.00 & 0.00 & 0.00 & 0.00 & 0.00 \\
 & \textit{macro-F1} & & \multicolumn{3}{c}{0.39} & \multicolumn{3}{c}{0.44} & \multicolumn{3}{c}{0.44} & \multicolumn{3}{c}{0.44} \\
\midrule
title severity & none & 9,899 & 1.00 & 0.99 & 1.00 & 1.00 & 1.00 & 1.00 & 1.00 & 1.00 & 1.00 & 1.00 & 1.00 & 1.00 \\
 & low & 27 & 0.41 & 0.26 & 0.32 & 0.59 & 0.37 & 0.45 & 0.47 & 0.26 & 0.33 & 0.56 & 0.37 & 0.44 \\
 & medium & 73 & 0.47 & 0.68 & 0.56 & 0.66 & 0.81 & 0.72 & 0.66 & 0.85 & 0.74 & 0.68 & 0.78 & 0.73 \\
 & high & 0 & 0.00 & 0.00 & 0.00 & 0.00 & 0.00 & 0.00 & 0.00 & 0.00 & 0.00 & 0.00 & 0.00 & 0.00 \\
 & \textit{QWK} & & \multicolumn{3}{c}{0.58} & \multicolumn{3}{c}{0.73} & \multicolumn{3}{c}{0.75} & \multicolumn{3}{c}{0.74} \\
\midrule
look warning & drinking / smoking & 1 & 0.00 & 0.00 & 0.00 & 0.00 & 0.00 & 0.00 & 0.00 & 0.00 & 0.00 & 0.00 & 0.00 & 0.00 \\
 & gore & 1 & 0.00 & 0.00 & 0.00 & 0.00 & 0.00 & 0.00 & 0.00 & 0.00 & 0.00 & 0.00 & 0.00 & 0.00 \\
 & horror & 35 & 0.02 & 0.83 & 0.04 & 0.00 & 0.00 & 0.00 & 0.00 & 0.00 & 0.00 & 0.56 & 0.14 & 0.23 \\
 & none & 9,949 & 1.00 & 0.83 & 0.90 & 0.99 & 1.00 & 1.00 & 0.99 & 1.00 & 1.00 & 1.00 & 1.00 & 1.00 \\
 & romance & 1 & 0.00 & 0.00 & 0.00 & 0.00 & 0.00 & 0.00 & 0.00 & 0.00 & 0.00 & 0.00 & 0.00 & 0.00 \\
 & unclear & 13 & 0.00 & 0.00 & 0.00 & 0.00 & 0.00 & 0.00 & 0.00 & 0.00 & 0.00 & 0.00 & 0.00 & 0.00 \\
 & \textit{macro-F1} & & \multicolumn{3}{c}{0.16} & \multicolumn{3}{c}{0.17} & \multicolumn{3}{c}{0.17} & \multicolumn{3}{c}{0.20} \\
\bottomrule
\end{tabular}
\caption{Per-class policy-task results. \textbf{Support}: class count; \textbf{P}/\textbf{R}/\textbf{F1}: argmax precision/recall/F1. Z/+: \flash{} zero-shot/adapted; 9B LoRA and 2B fine-tuned are fixed-head baselines.}
\label{tab:policy-classes}
\end{table*}

\subsection{Generative backbone prompts}
\label{app:backbone-prompts}

Joint-schema backbones use greedy decoding with the templates below. Invalid or out-of-schema JSON is dropped, so
some questions have fewer parsed examples.

\paragraph{System.}
\begin{quote}\small\ttfamily
You are a deterministic industrial classification system. Use only the supplied state and image. Follow the requested answer types and allowed option IDs exactly. Return valid JSON only, with no explanation.
\end{quote}

\paragraph{User (joint layout).}
\begin{quote}\small\ttfamily
Answer every classification question below for the supplied state.

Return exactly one JSON object. Each key must be a question ID from the schema, in the same order. For a `choice' question, return exactly one key from its `criteria' object. For a `noul' question, return `true' or `false'. For a `score' question, return one allowed numeric score. Do not omit questions or add keys.

State:

\{state\}

Question schema:

\{questions\_json\}
\end{quote}

\section{Model Selection}
\label{app:model-selection}

We screened models available on 2026-10-18 for open weights, image input, joint inference and commercial use.
Only the Clef family met all four requirements; the screen is not an accuracy ranking (Table~\ref{tab:model-screen}).

\begin{table*}[p]
\centering
\scriptsize
\definecolor{includedrow}{HTML}{E8F3EA}
\definecolor{excludedrow}{HTML}{F2F3F5}
\setlength{\tabcolsep}{3pt}
\begin{tabular}{@{}>{\raggedright\arraybackslash}p{5.2cm}
>{\raggedright\arraybackslash}p{4.4cm}
>{\centering\arraybackslash}p{0.8cm}
>{\centering\arraybackslash}p{1.1cm}
>{\raggedright\arraybackslash}p{1.8cm}@{}}
\toprule
Model & Backbone & Image & Joint pass & License \\
\midrule
\rowcolor{includedrow}
\nolinkurl{Cloudflare/clef} &
Qwen3.8-27B \citep{cloudflare2026modelcards,qwen2026qwen38} & \checkmark & \checkmark & Apache-2.0 \\
\addlinespace
\rowcolor{includedrow}
\nolinkurl{Cloudflare/clef-flash} &
Qwen3.5-9B \citep{cloudflare2026modelcards,qwen2026qwen35} & \checkmark & \checkmark & Apache-2.0 \\
\addlinespace
\rowcolor{includedrow}
\nolinkurl{Cloudflare/clef-omni} &
Qwen3-Omni-30B-A3B-Instruct (Thinker) \citep{cloudflare2026modelcards,qwen2025omni} &
\checkmark & \checkmark & Apache-2.0 \\
\addlinespace
\rowcolor{excludedrow}
\nolinkurl{autotrust/JEV-27B-VL} &
Qwen3.8-27B \citep{autotrust2026modelcards,qwen2026qwen38} & \checkmark & -- & Apache-2.0 \\
\addlinespace
\rowcolor{excludedrow}
\nolinkurl{akhilaaa3/Jev-Omni} &
Gemma 4 12B IT \citep{akhil2026jevomni,gemma2026report} & \checkmark & -- & Apache-2.0 \\
\addlinespace
\rowcolor{excludedrow}
\nolinkurl{guanxuyu/visual-jev-4b-answer-sft} &
Qwen3-VL-4B-Instruct \citep{yu2026visualjev,qwen2025vl} & \checkmark & -- & Apache-2.0 \\
\addlinespace
\rowcolor{excludedrow}
\nolinkurl{openjev/openjev} &
Qwen3.8-27B \citep{openjev2026modelcard,qwen2026qwen38} & \checkmark & -- & CC BY-NC 4.0 \\
\addlinespace
\rowcolor{excludedrow}
TypeSafe Jev & Undisclosed \citep{almeida2026jev} & -- & ? & closed service \\
\addlinespace
\rowcolor{excludedrow}
\nolinkurl{bespokelabs/Bespoke-Nimble-9B} &
Qwen3.5-9B (LoRA) \citep{bespoke2026nimble,qwen2026qwen35} &
-- & -- & Apache-2.0 \\
\addlinespace
\rowcolor{excludedrow}
\nolinkurl{autotrust/JEV-9B}; \nolinkurl{autotrust/JEV-35B} &
Qwen3.5-9B; Qwen3.5-35B-A3B \citep{autotrust2026modelcards,qwen2026qwen35} &
\checkmark & -- & Apache-2.0 \\
\addlinespace
\rowcolor{excludedrow}
\nolinkurl{ZefanCai/Open-Jev-9B}; \nolinkurl{ZefanCai/Open-Jev-27B-v1.1} &
Qwen3.5-9B; Qwen3.8-27B \citep{zefan2026openjev,qwen2026qwen35,qwen2026qwen38} &
-- & -- & Apache-2.0 \\
\addlinespace
\rowcolor{excludedrow}
\nolinkurl{convaiinnovations/laya} &
ModernBERT-large \citep{laya2026modelcard,warner2024modernbert} &
-- & \checkmark & Apache-2.0 \\
\addlinespace
\rowcolor{excludedrow}
\nolinkurl{MoritzLaurer/deberta-v3-large-zeroshot-v2.0} &
DeBERTa-v3-large \citep{laurer2024modelcards,he2023debertav3} &
-- & -- & MIT \\
\addlinespace
\rowcolor{excludedrow}
\nolinkurl{MoritzLaurer/ModernBERT-large-zeroshot-v2.0} &
ModernBERT-large \citep{laurer2024modelcards,warner2024modernbert} &
-- & -- & Apache-2.0 \\
\addlinespace
\rowcolor{excludedrow}
GLiClass family &
DeBERTa-v3 or ModernBERT, depending on checkpoint
\citep{stepanov2025gliclass,he2023debertav3,warner2024modernbert} &
-- & -- & varies \\
\bottomrule
\end{tabular}
\caption{Decision-model screen. \checkmark{}: supported; --: unsupported; ?: undisclosed. Green rows meet all four
requirements; gray rows do not.}
\label{tab:model-screen}
\end{table*}

\section{Model Inputs and Example Questions}
\label{app:inputs}

We illustrate the schema format \citep{almeida2026jev,cloudflare2026modelcards} with two questions from each
surface. For reasons of commercial confidentiality, we do not publish the full operational question sets or
annotation rubrics. Appendix~\ref{app:per-question-results} reports results for all 85 tasks, not just the examples below.

\subsection{Items}
Given the title and thumbnail:
\begin{itemize}\setlength{\itemsep}{0pt}
\item \texttt{main\_color} (\textit{Choice}): What is the item's dominant colour, ignoring the background?
\item \texttt{material\_metal} (\textit{Noul}): Does the item have metal or metallic parts?
\end{itemize}

\subsection{Looks}
Given the outfit render, rate each question from 1 to 5:
\begin{itemize}\setlength{\itemsep}{0pt}
\item \texttt{creativity} (\textit{Score}): How creative is the outfit compared with a default avatar?
\item \texttt{consistency} (\textit{Score}): How well do the outfit's elements fit a common theme?
\end{itemize}

\subsection{Queries}
Given the search text:
\begin{itemize}\setlength{\itemsep}{0pt}
\item \texttt{category} (\textit{Choice}): Which top-level category is requested (e.g., clothing or accessories)?
\item \texttt{at\_sweaters} (\textit{Noul}): Is the query looking for sweaters or hoodies?
\end{itemize}

\section{Per-Question Results}
\label{app:per-question-results}

Table~\ref{tab:all-questions} reports every question behind Figure~\ref{fig:results}; item results use the uniform
10,000-example test set.

\definecolor{resultstripe}{HTML}{F6F8FA}
\definecolor{resultgroup}{HTML}{DCE8F2}
\definecolor{resultaccent}{HTML}{1F5A8A}
\newcommand{\resulthead}[1]{\textbf{#1}}
\newcommand{\resultsubhead}[1]{\textbf{#1}}

\begin{table*}[p]
\centering
\footnotesize
\setlength{\tabcolsep}{2pt}
\renewcommand{\arraystretch}{1.14}
\begin{tabular*}{\textwidth}{@{\extracolsep{\fill}}@{}llr rrrrrrrrrrr@{}}
\toprule
 & & & \multicolumn{2}{c}{\resulthead{Baselines}} & \multicolumn{3}{c}{\resulthead{\clef{} (C)}} & \multicolumn{3}{c}{\resulthead{\flash{} (F)}} & \multicolumn{3}{c}{\resulthead{\omni{} (O)}} \\
\cmidrule(lr){4-5} \cmidrule(lr){6-8} \cmidrule(lr){9-11} \cmidrule(lr){12-14}
\resultsubhead{Surf.} & \resultsubhead{Question} & \resultsubhead{Met.} & \resultsubhead{9B} & \resultsubhead{2B} & \resultsubhead{B} & \resultsubhead{Z} & \resultsubhead{+} & \resultsubhead{B} & \resultsubhead{Z} & \resultsubhead{+} & \resultsubhead{B} & \resultsubhead{Z} & \resultsubhead{+} \\
\midrule
Item & shopping category (18-way) & Acc. & 0.865 & 0.873 & 0.668 & 0.695 & \textbf{0.884} & 0.643 & 0.689 & \underline{0.880} & 0.665 & 0.688 & 0.870 \\
\rowcolor{resultstripe}
Item & body region (17-way) & Acc. & 0.840 & 0.849 & 0.631 & 0.636 & \textbf{0.857} & 0.660 & 0.664 & \underline{0.852} & 0.634 & 0.564 & 0.842 \\
Item & functional category (10-way) & Acc. & 0.820 & 0.820 & 0.630 & 0.707 & \textbf{0.832} & 0.501 & 0.673 & \underline{0.828} & 0.655 & 0.576 & 0.820 \\
\rowcolor{resultstripe}
Item & dominant color (11-way) & Acc. & 0.847 & 0.846 & 0.809 & 0.806 & \textbf{0.853} & 0.799 & 0.804 & \underline{0.852} & 0.762 & 0.795 & 0.843 \\
Item & theme: cute / kawaii & AUROC & 0.957 & 0.958 & 0.863 & 0.937 & \textbf{0.961} & 0.846 & 0.925 & \underline{0.960} & 0.845 & 0.937 & 0.958 \\
\rowcolor{resultstripe}
Item & theme: anime & AUROC & 0.951 & 0.950 & 0.844 & 0.918 & \textbf{0.956} & 0.826 & 0.914 & \underline{0.953} & 0.828 & 0.900 & 0.951 \\
Item & theme: casual & AUROC & 0.926 & 0.930 & 0.786 & 0.902 & \textbf{0.937} & 0.670 & 0.844 & \underline{0.933} & 0.695 & 0.873 & 0.930 \\
\rowcolor{resultstripe}
Item & theme: fantasy & AUROC & 0.943 & 0.942 & 0.806 & 0.917 & \textbf{0.946} & 0.644 & 0.912 & \underline{0.945} & 0.750 & 0.909 & 0.941 \\
Item & theme: alternative & AUROC & 0.930 & \underline{0.935} & 0.818 & 0.901 & \textbf{0.936} & 0.716 & 0.896 & 0.934 & 0.784 & 0.898 & 0.929 \\
\rowcolor{resultstripe}
Item & theme: streetwear & AUROC & 0.943 & 0.947 & 0.748 & 0.926 & \textbf{0.952} & 0.555 & 0.916 & \underline{0.948} & 0.652 & 0.911 & 0.945 \\
Item & theme: Y2K / retro & AUROC & 0.870 & \underline{0.876} & 0.658 & 0.825 & \textbf{0.881} & 0.607 & 0.834 & 0.875 & 0.653 & 0.814 & 0.869 \\
\rowcolor{resultstripe}
Item & theme: gothic & AUROC & 0.939 & 0.939 & 0.840 & 0.916 & \textbf{0.947} & 0.716 & 0.908 & \underline{0.943} & 0.822 & 0.926 & 0.940 \\
Item & theme: pastel & AUROC & 0.963 & 0.966 & 0.876 & 0.941 & \underline{0.967} & 0.811 & 0.938 & \textbf{0.968} & 0.786 & 0.936 & 0.966 \\
\rowcolor{resultstripe}
Item & theme: animal & AUROC & 0.982 & 0.981 & 0.923 & 0.964 & \underline{0.983} & 0.896 & 0.968 & \textbf{0.984} & 0.916 & 0.969 & 0.981 \\
Item & style: cartoonish & AUROC & 0.884 & 0.888 & 0.729 & 0.782 & \textbf{0.899} & 0.651 & 0.741 & \underline{0.897} & 0.727 & 0.774 & 0.888 \\
\rowcolor{resultstripe}
Item & style: minimalist & AUROC & 0.903 & 0.905 & 0.799 & 0.856 & \textbf{0.913} & 0.726 & 0.870 & \underline{0.910} & 0.678 & 0.862 & 0.900 \\
Item & style: realistic & AUROC & 0.876 & 0.875 & 0.688 & 0.793 & \textbf{0.883} & 0.554 & 0.779 & \underline{0.881} & 0.523 & 0.805 & 0.872 \\
\rowcolor{resultstripe}
Item & style: blocky / low-poly & AUROC & 0.918 & 0.917 & 0.761 & 0.830 & \textbf{0.931} & 0.713 & 0.828 & \underline{0.929} & 0.747 & 0.758 & 0.918 \\
Item & style: ornate & AUROC & 0.943 & 0.943 & 0.828 & 0.909 & \underline{0.947} & 0.711 & 0.898 & \textbf{0.950} & 0.820 & 0.914 & 0.942 \\
\rowcolor{resultstripe}
Item & material: fabric & AUROC & 0.976 & 0.976 & 0.883 & 0.964 & \underline{0.980} & 0.787 & 0.936 & \textbf{0.980} & 0.859 & 0.954 & 0.977 \\
Item & material: metal & AUROC & 0.966 & 0.967 & 0.856 & 0.955 & \textbf{0.971} & 0.771 & 0.940 & \underline{0.969} & 0.802 & 0.950 & 0.968 \\
\rowcolor{resultstripe}
Item & material: fur / plush & AUROC & 0.972 & 0.972 & 0.857 & 0.945 & \textbf{0.978} & 0.730 & 0.897 & \underline{0.977} & 0.733 & 0.947 & 0.975 \\
Item & material: leather & AUROC & 0.955 & 0.963 & 0.717 & 0.940 & \textbf{0.969} & 0.671 & 0.921 & \underline{0.967} & 0.613 & 0.929 & 0.965 \\
\rowcolor{resultstripe}
Item & material: glass / crystal & AUROC & 0.950 & 0.960 & 0.725 & 0.943 & \underline{0.963} & 0.644 & 0.926 & \textbf{0.965} & 0.635 & 0.931 & 0.958 \\
Item & title sensitive & AUROC & 0.971 & 0.978 & 0.681 & 0.951 & \textbf{0.984} & 0.727 & 0.946 & \underline{0.979} & 0.777 & 0.942 & 0.966 \\
\rowcolor{resultstripe}
Item & title severity (4 levels) & QWK & \underline{0.750} & 0.740 & 0.516 & 0.647 & \textbf{0.779} & 0.414 & 0.579 & 0.733 & 0.485 & 0.476 & 0.682 \\
Item & title action (4-way) & M-F1 & 0.439 & 0.438 & 0.374 & 0.397 & \textbf{0.687} & 0.342 & 0.394 & 0.438 & 0.357 & \underline{0.624} & 0.429 \\
\rowcolor{resultstripe}
Item & title: politics & AUROC & 0.961 & \textbf{0.968} & 0.556 & 0.913 & \underline{0.963} & 0.651 & 0.936 & 0.960 & 0.583 & 0.877 & 0.962 \\
Item & title: geopolitical & AUROC & 1.000 & \underline{1.000} & 0.846 & 0.939 & 1.000 & 0.846 & 0.922 & \textbf{1.000} & 0.845 & 0.963 & 0.958 \\
\rowcolor{resultstripe}
Item & title: religion/ethnicity & AUROC & 0.968 & \underline{0.998} & 0.683 & 0.993 & \textbf{0.999} & 0.778 & 0.986 & 0.991 & 0.791 & 0.964 & 0.993 \\
Item & title: military/law & AUROC & 1.000 & 1.000 & 0.959 & 0.998 & \textbf{1.000} & 0.992 & 0.996 & 1.000 & 0.989 & 0.996 & \underline{1.000} \\
\rowcolor{resultstripe}
Item & title: country or flag & AUROC & 1.000 & 1.000 & 0.996 & 1.000 & \underline{1.000} & 0.994 & 1.000 & \textbf{1.000} & 0.997 & 0.999 & 1.000 \\
Item & title: benign cultural & AUROC & 0.943 & \underline{0.967} & 0.723 & 0.779 & \textbf{0.969} & 0.667 & 0.804 & 0.963 & 0.660 & 0.847 & 0.945 \\
\rowcolor{resultstripe}
Item & title: benign sports & AUROC & 0.996 & 0.998 & 0.979 & 0.997 & \textbf{0.999} & 0.828 & 0.996 & \underline{0.999} & 0.945 & 0.996 & 0.999 \\
\addlinespace[1pt]
\cmidrule{1-14}
\addlinespace[1pt]
Look & style gender (3-way) & Acc. & \underline{0.967} & \textbf{0.969} & 0.891 & 0.641 & 0.964 & 0.857 & 0.768 & 0.966 & 0.660 & 0.830 & 0.966 \\
\rowcolor{resultstripe}
Look & keep out of curated lists & AUROC & 0.877 & \textbf{0.908} & 0.517 & 0.532 & \underline{0.888} & 0.500 & 0.508 & 0.883 & 0.500 & 0.510 & 0.857 \\
Look & filter reason (6-way) & Acc. & 0.875 & \textbf{0.889} & 0.777 & 0.672 & \underline{0.879} & 0.807 & 0.734 & 0.874 & 0.831 & 0.679 & 0.865 \\
\rowcolor{resultstripe}
Look & warning (6-way) & M-F1 & 0.166 & \textbf{0.204} & 0.178 & \underline{0.180} & 0.166 & 0.163 & 0.157 & 0.166 & 0.157 & 0.159 & 0.166 \\
Look & creativity (1--5) & $\rho$ & 0.619 & \textbf{0.704} & 0.145 & 0.136 & \underline{0.630} & 0.169 & 0.132 & 0.609 & 0.047 & 0.174 & 0.538 \\
\rowcolor{resultstripe}
Look & visual appeal (1--5) & $\rho$ & 0.624 & \textbf{0.725} & 0.164 & 0.195 & \underline{0.637} & 0.165 & 0.231 & 0.625 & 0.145 & 0.266 & 0.529 \\
Look & consistency (1--5) & $\rho$ & 0.604 & \textbf{0.714} & 0.121 & 0.160 & \underline{0.622} & 0.118 & 0.189 & 0.604 & 0.047 & 0.170 & 0.505 \\
\bottomrule
\end{tabular*}
\caption{All 85 questions. \textbf{9B}: matched LoRA fixed-head baseline; \textbf{2B}: fully fine-tuned Qwen3-VL-2B. \textbf{C}/\textbf{F}/\textbf{O}: \clef{}/\flash{}/\omni{}; \textbf{B}/\textbf{Z}/\textbf{+}: backbone/zero-shot/adapted. \textbf{Acc.}: accuracy; \textbf{M-F1}: macro-F1; \textbf{QWK}: quadratic weighted kappa. Best is \textbf{bold}; second is \underline{underlined}.}
\label{tab:all-questions}
\end{table*}

\begin{table*}[p]
\centering
\footnotesize
\setlength{\tabcolsep}{2pt}
\renewcommand{\arraystretch}{1.14}
\begin{tabular*}{\textwidth}{@{\extracolsep{\fill}}@{}lr rrrrrrrrrrr@{}}
\toprule
 & & \multicolumn{2}{c}{\resulthead{Baselines}} & \multicolumn{3}{c}{\resulthead{\clef{} (C)}} & \multicolumn{3}{c}{\resulthead{\flash{} (F)}} & \multicolumn{3}{c}{\resulthead{\omni{} (O)}} \\
\cmidrule(lr){3-4} \cmidrule(lr){5-7} \cmidrule(lr){8-10} \cmidrule(lr){11-13}
\resultsubhead{Question} & \resultsubhead{Met.} & \resultsubhead{9B} & \resultsubhead{2B} & \resultsubhead{B} & \resultsubhead{Z} & \resultsubhead{+} & \resultsubhead{B} & \resultsubhead{Z} & \resultsubhead{+} & \resultsubhead{B} & \resultsubhead{Z} & \resultsubhead{+} \\
\midrule
\rowcolor{resultgroup}
\multicolumn{13}{l}{\textcolor{resultaccent}{\textbf{Core query decisions}}} \\
search intent (3-way) & Acc. & \underline{0.801} & 0.784 & 0.572 & 0.585 & \textbf{0.806} & 0.580 & 0.420 & 0.796 & 0.511 & 0.375 & 0.799 \\
\rowcolor{resultstripe}
top category (11-way) & Acc. & 0.731 & 0.726 & 0.585 & 0.577 & \textbf{0.742} & 0.514 & 0.285 & \underline{0.738} & 0.517 & 0.457 & 0.721 \\
language (12-way) & Acc. & 0.974 & 0.967 & 0.933 & 0.938 & \textbf{0.977} & 0.923 & 0.874 & 0.974 & 0.934 & 0.852 & \underline{0.975} \\
\rowcolor{resultgroup}
\multicolumn{13}{l}{\textcolor{resultaccent}{\textbf{Target asset types}}} \\
hair accessories & AUROC & 0.920 & 0.914 & 0.663 & 0.825 & \textbf{0.923} & 0.650 & 0.809 & \underline{0.921} & 0.679 & 0.825 & 0.909 \\
\rowcolor{resultstripe}
classic heads & AUROC & 0.982 & 0.978 & 0.802 & 0.965 & \textbf{0.989} & 0.802 & 0.978 & 0.972 & 0.886 & \underline{0.986} & 0.967 \\
classic faces & AUROC & \underline{0.984} & 0.975 & 0.775 & 0.956 & 0.969 & 0.607 & 0.955 & 0.976 & 0.698 & 0.949 & \textbf{0.985} \\
\rowcolor{resultstripe}
full bodies & AUROC & \textbf{0.947} & 0.940 & 0.702 & 0.906 & \underline{0.947} & 0.588 & 0.867 & 0.939 & 0.574 & 0.876 & 0.933 \\
full masks & AUROC & 0.890 & 0.892 & 0.549 & 0.770 & \textbf{0.911} & 0.543 & 0.752 & \underline{0.903} & 0.536 & 0.736 & 0.891 \\
\rowcolor{resultstripe}
dynamic heads & AUROC & 0.947 & 0.948 & 0.529 & 0.846 & \textbf{0.954} & 0.540 & 0.788 & \underline{0.950} & 0.516 & 0.811 & 0.947 \\
T-shirts & AUROC & 0.976 & \underline{0.978} & 0.565 & 0.865 & \textbf{0.981} & 0.529 & 0.812 & 0.977 & 0.546 & 0.784 & 0.973 \\
\rowcolor{resultstripe}
shirts & AUROC & 0.972 & \underline{0.974} & 0.710 & 0.888 & \textbf{0.976} & 0.744 & 0.807 & 0.973 & 0.708 & 0.861 & 0.971 \\
sweaters & AUROC & 0.973 & 0.979 & 0.583 & 0.772 & \textbf{0.980} & 0.572 & 0.843 & \underline{0.980} & 0.581 & 0.830 & 0.976 \\
\rowcolor{resultstripe}
jackets & AUROC & 0.948 & 0.950 & 0.563 & 0.790 & \underline{0.953} & 0.544 & 0.776 & \textbf{0.957} & 0.553 & 0.767 & 0.950 \\
pants & AUROC & \textbf{0.970} & \underline{0.969} & 0.697 & 0.893 & 0.966 & 0.653 & 0.848 & 0.966 & 0.635 & 0.873 & 0.965 \\
\rowcolor{resultstripe}
dresses / skirts & AUROC & 0.971 & \textbf{0.976} & 0.690 & 0.924 & \underline{0.975} & 0.666 & 0.903 & 0.973 & 0.659 & 0.900 & 0.970 \\
shorts & AUROC & 0.975 & \textbf{0.980} & 0.605 & 0.866 & \underline{0.979} & 0.589 & 0.890 & 0.978 & 0.589 & 0.805 & 0.972 \\
\rowcolor{resultstripe}
classic shirts & AUROC & 0.960 & \textbf{0.988} & 0.548 & 0.953 & 0.978 & 0.548 & 0.947 & 0.978 & 0.500 & 0.954 & \underline{0.981} \\
classic T-shirts & AUROC & \underline{0.982} & \textbf{0.985} & 0.500 & 0.891 & 0.981 & 0.514 & 0.929 & 0.963 & 0.500 & 0.929 & 0.973 \\
\rowcolor{resultstripe}
classic pants & AUROC & 0.957 & \textbf{0.991} & 0.548 & 0.830 & \underline{0.963} & 0.524 & 0.884 & 0.943 & 0.500 & 0.897 & 0.934 \\
shoes & AUROC & \textbf{0.981} & \underline{0.980} & 0.868 & 0.952 & 0.976 & 0.847 & 0.914 & 0.976 & 0.823 & 0.912 & 0.968 \\
\rowcolor{resultstripe}
bodysuits & AUROC & 0.955 & 0.965 & 0.604 & 0.833 & \textbf{0.967} & 0.510 & 0.840 & \underline{0.965} & 0.530 & 0.874 & 0.961 \\
head accessories & AUROC & 0.876 & 0.867 & 0.552 & 0.771 & \textbf{0.883} & 0.550 & 0.768 & \underline{0.876} & 0.572 & 0.744 & 0.865 \\
\rowcolor{resultstripe}
face accessories & AUROC & 0.879 & 0.871 & 0.524 & 0.751 & \textbf{0.885} & 0.523 & 0.779 & \underline{0.879} & 0.522 & 0.752 & 0.867 \\
neck accessories & AUROC & 0.883 & 0.866 & 0.580 & 0.725 & \textbf{0.886} & 0.564 & 0.742 & \underline{0.883} & 0.572 & 0.758 & 0.864 \\
\rowcolor{resultstripe}
shoulder accessories & AUROC & 0.865 & 0.860 & 0.503 & 0.720 & \textbf{0.876} & 0.504 & 0.733 & \underline{0.870} & 0.504 & 0.725 & 0.856 \\
front accessories & AUROC & \underline{0.859} & 0.854 & 0.507 & 0.729 & \textbf{0.865} & 0.501 & 0.738 & 0.856 & 0.501 & 0.736 & 0.839 \\
\rowcolor{resultstripe}
back accessories & AUROC & \underline{0.881} & 0.869 & 0.527 & 0.746 & \textbf{0.887} & 0.516 & 0.791 & 0.881 & 0.519 & 0.772 & 0.871 \\
waist accessories & AUROC & \underline{0.879} & 0.872 & 0.522 & 0.699 & \textbf{0.888} & 0.516 & 0.762 & 0.879 & 0.530 & 0.763 & 0.870 \\
\rowcolor{resultstripe}
gear & AUROC & 0.973 & 0.965 & 0.799 & 0.930 & \textbf{0.976} & 0.683 & 0.920 & 0.972 & 0.728 & 0.924 & \underline{0.975} \\
emotes & AUROC & 0.943 & 0.942 & 0.636 & 0.893 & \underline{0.949} & 0.611 & 0.885 & \textbf{0.951} & 0.608 & 0.889 & 0.937 \\
\rowcolor{resultstripe}
eye makeup & AUROC & \textbf{0.995} & 0.984 & 0.645 & 0.934 & \underline{0.990} & 0.777 & 0.957 & 0.988 & 0.704 & 0.932 & 0.951 \\
face makeup & AUROC & 0.974 & 0.978 & 0.693 & 0.935 & \underline{0.982} & 0.638 & 0.949 & \textbf{0.982} & 0.686 & 0.939 & 0.968 \\
\rowcolor{resultstripe}
lip makeup & AUROC & \underline{0.997} & 0.989 & 0.629 & 0.850 & 0.997 & 0.759 & 0.962 & \textbf{0.997} & 0.796 & 0.962 & 0.971 \\
eyelashes & AUROC & \underline{0.988} & \textbf{0.995} & 0.833 & 0.975 & 0.966 & 0.848 & 0.982 & 0.973 & 0.878 & 0.980 & 0.976 \\
\rowcolor{resultstripe}
eyebrows & AUROC & 0.995 & 0.997 & 0.678 & 0.756 & \textbf{1.000} & 0.714 & 0.984 & \underline{0.999} & 0.821 & 0.997 & 0.999 \\
animation bundles & AUROC & \underline{0.978} & \textbf{0.981} & 0.597 & 0.938 & 0.975 & 0.553 & 0.924 & 0.971 & 0.561 & 0.919 & 0.977 \\
\rowcolor{resultgroup}
\multicolumn{13}{l}{\textcolor{resultaccent}{\textbf{Query attributes}}} \\
character flag & AUROC & 0.973 & 0.968 & 0.838 & 0.948 & \textbf{0.979} & 0.789 & 0.931 & \underline{0.975} & 0.814 & 0.945 & 0.973 \\
\rowcolor{resultstripe}
creator-query flag & AUROC & \textbf{0.907} & 0.897 & 0.565 & 0.844 & \underline{0.906} & 0.601 & 0.818 & 0.899 & 0.540 & 0.825 & 0.895 \\
price-constraint flag & AUROC & 0.999 & 0.999 & 0.968 & 0.996 & \textbf{1.000} & 0.967 & 0.997 & 0.998 & 0.939 & 0.997 & \underline{0.999} \\
\rowcolor{resultstripe}
color flag & AUROC & 0.955 & 0.943 & 0.722 & 0.803 & \textbf{0.962} & 0.698 & 0.747 & \underline{0.957} & 0.717 & 0.735 & 0.953 \\
style flag & AUROC & 0.920 & 0.908 & 0.639 & 0.822 & \textbf{0.928} & 0.573 & 0.791 & \underline{0.924} & 0.577 & 0.776 & 0.921 \\
\rowcolor{resultstripe}
negative-constraint flag & AUROC & 0.996 & \textbf{0.998} & 0.907 & 0.996 & 0.987 & 0.817 & 0.977 & \underline{0.997} & 0.817 & 0.993 & 0.970 \\
misspelling flag & AUROC & 0.946 & 0.930 & 0.734 & 0.878 & \textbf{0.956} & 0.589 & 0.825 & \underline{0.949} & 0.592 & 0.816 & 0.945 \\
\rowcolor{resultstripe}
free-intent flag & AUROC & 0.982 & 0.985 & 0.958 & 0.977 & \textbf{0.988} & 0.951 & 0.981 & \underline{0.988} & 0.958 & 0.974 & 0.978 \\
\bottomrule
\end{tabular*}
\caption{Query results continuing Table~\ref{tab:all-questions}; bands group question families.}
\end{table*}

\section{Supervised Baselines}
\label{app:baselines}

The matched baselines use \flash{}'s Qwen3.5-9B backbone as a frozen probe or a LoRA fixed-head classifier; the 2B
fully fine-tuned classifier is a cross-size reference. Table~\ref{tab:baselines-summary} summarizes all baselines,
and Table~\ref{tab:baselines-questions} and its continuation report every question.

\paragraph{Shared protocol.}
Each baseline uses the decision models' train, validation and test splits and one seed. Inputs contain the state and,
for items and looks, the image composited on white, but not the question schema.

\paragraph{Linear probes.}
Frozen features come from \texttt{Qwen3-VL-Embedding-2B},
\texttt{Qwen3-Embedding-0.6B} for text, or mean-pooled final states of
Qwen3.5-0.8B, Qwen3-VL-2B and Qwen3.5-9B. Each question gets a standardized
\(L_2\) logistic regression; validation selects \(C\in\{10^{-4},10^{-3},\ldots,10\}\) and class weighting. Look
scores use expected rounded levels.

\paragraph{Fine-tuning.}
Fine-tuned baselines add one head per question to masked-mean final states and train all surface questions jointly.
Full fine-tuning updates Qwen3.5-0.8B or Qwen3-VL-2B using summed cross-entropy and lowest validation loss. AdamW
uses model learning rate \(2\times10^{-5}\) or \(10^{-5}\), respectively, head rate \(10^{-3}\), 5\% warm-up,
cosine decay, batch 32 (64 for queries), and two epochs (three for looks). The Qwen3.5-9B LoRA baseline otherwise
matches \flash{}'s recipe (Table~\ref{tab:finetune-details}) but replaces the schema and joint head with random
fixed heads. Their learning rate is \(10^{-3}\); 9B\(^\ast\) uses \flash{}'s \(5\times10^{-5}\).

\paragraph{Simple probe.}
A simple probe (\textbf{Sim.}) combines frozen \texttt{dfn2b/ViT-B-16} image embeddings \citep{fang2024data} with
a 256-dimensional title hash for items or a 2,048-dimensional query hash. It fits balanced \(L_2\) logistic
regression with validation-selected \(C\in\{10^{-4},10^{-2},1,10^{2},10^{4}\}\); feature maps use training data
only. Its saved outputs do not support the three policy metrics.

\definecolor{baselinestripe}{HTML}{F6F8FA}

\begin{table*}[]
\centering
\footnotesize
\setlength{\tabcolsep}{4pt}
\begin{tabular}{@{}lrrrrrrrrr@{}}
\toprule
 & & \multicolumn{3}{c}{\textbf{Median}} & \multicolumn{3}{c}{\textbf{Questions}} & \multicolumn{2}{c}{\textbf{Paired vs.\ F+}} \\
\cmidrule(lr){3-5} \cmidrule(lr){6-8} \cmidrule(lr){9-10}
\textbf{Method} & \textbf{$n$} & \textbf{Item} & \textbf{Look} & \textbf{Qry.} & \textbf{$>$F Z} & \textbf{$\geq$F+$-$0.01} & \textbf{$>$F+} & \textbf{Better} & \textbf{Worse} \\
\midrule
Probe, Qwen3.5-9B & 85 & 0.925 & 0.552 & 0.958 & 75 & 25 & 8 & 1 & 64 \\
LoRA, Qwen3.5-9B, head LR $10^{-3}$ & 85 & 0.943 & 0.624 & 0.965 & 84 & 75 & 24 & 3 & 30 \\
\midrule
Simple probe (ViT / hash) & 82 & 0.909 & 0.550 & 0.768 & 34 & 3 & 0 & --- & --- \\
Probe, Qwen3-Embedding-0.6B & 78 & 0.875 & --- & 0.921 & 50 & 11 & 5 & --- & --- \\
Probe, Qwen3-VL-Embedding-2B & 85 & 0.940 & 0.519 & 0.952 & 81 & 24 & 7 & 1 & 61 \\
Probe, Qwen3.5-0.8B & 85 & 0.903 & 0.501 & 0.911 & 57 & 7 & 1 & --- & --- \\
Probe, Qwen3-VL-2B & 85 & 0.914 & 0.534 & 0.936 & 68 & 10 & 4 & --- & --- \\
Full fine-tuning, Qwen3.5-0.8B & 85 & 0.947 & 0.692 & 0.953 & 80 & 56 & 17 & 7 & 42 \\
Full fine-tuning, Qwen3-VL-2B & 85 & 0.948 & 0.725 & 0.967 & 85 & 76 & 29 & 9 & 32 \\
LoRA, Qwen3.5-9B, head LR $5{\times}10^{-5}$ & 85 & 0.943 & 0.636 & 0.955 & 81 & 68 & 17 & 4 & 40 \\
\midrule
\flash{} + LoRA & 85 & 0.951 & 0.625 & 0.965 & --- & --- & --- & --- & --- \\
\flash{} zero-shot & 85 & 0.910 & 0.231 & 0.857 & --- & --- & --- & --- & --- \\
\bottomrule
\end{tabular}
\caption{Supervised baselines over 85 questions. Medians are by surface; $n$ is available questions. \textbf{Questions} counts point estimates relative to \flash{} zero-shot (F Z) or adapted (F+); \textbf{Paired} counts significant differences from F+. ---: unavailable or not tested.}
\label{tab:baselines-summary}
\end{table*}

\begin{table*}[p]
\centering
\footnotesize
\setlength{\tabcolsep}{2pt}
\renewcommand{\arraystretch}{1.14}
\begin{tabular*}{\textwidth}{@{\extracolsep{\fill}}@{}llrrrrrrrrrrrr@{}}
\toprule
&&& \multicolumn{6}{c}{\textbf{Linear probing}} & \multicolumn{2}{c}{\textbf{\shortstack{Full\\fine-tuning}}} & \multicolumn{2}{c}{\textbf{LoRA}} & \multicolumn{1}{c}{\textbf{Ref.}} \\
\cmidrule(lr){4-9} \cmidrule(lr){10-11} \cmidrule(lr){12-13} \cmidrule(lr){14-14}
\textbf{Surf.} & \textbf{Question} & \textbf{Met.} & \textbf{Sim.} & \textbf{TE} & \textbf{VE} & \textbf{0.8B} & \textbf{2B} & \textbf{9B} & \textbf{0.8B} & \textbf{2B} & \textbf{9B} & \textbf{9B$^\ast$} & \textbf{F+} \\
\midrule
Item & shopping category (18-way) & Acc. & 0.781 & 0.749 & 0.845 & 0.751 & 0.793 & 0.800 & \underline{0.874} & 0.873 & 0.865 & 0.860 & \textbf{0.880} \\
\rowcolor{baselinestripe}
Item & body region (17-way) & Acc. & 0.746 & 0.744 & 0.818 & 0.744 & 0.776 & 0.779 & 0.847 & \underline{0.849} & 0.840 & 0.837 & \textbf{0.852} \\
Item & functional category (10-way) & Acc. & 0.716 & 0.763 & 0.804 & 0.770 & 0.786 & 0.789 & 0.816 & 0.820 & \underline{0.820} & 0.816 & \textbf{0.828} \\
\rowcolor{baselinestripe}
Item & dominant color (11-way) & Acc. & 0.784 & 0.583 & 0.813 & 0.774 & 0.785 & 0.796 & \underline{0.850} & 0.846 & 0.847 & 0.846 & \textbf{0.852} \\
Item & theme: cute / kawaii & AUROC & 0.936 & 0.908 & 0.952 & 0.930 & 0.940 & 0.944 & 0.957 & \underline{0.958} & 0.957 & 0.957 & \textbf{0.960} \\
\rowcolor{baselinestripe}
Item & theme: anime & AUROC & 0.922 & 0.908 & 0.944 & 0.918 & 0.924 & 0.933 & 0.951 & 0.950 & 0.951 & \underline{0.952} & \textbf{0.953} \\
Item & theme: casual & AUROC & 0.888 & 0.862 & 0.917 & 0.895 & 0.905 & 0.908 & 0.926 & \underline{0.930} & 0.926 & 0.928 & \textbf{0.933} \\
\rowcolor{baselinestripe}
Item & theme: fantasy & AUROC & 0.901 & 0.871 & 0.933 & 0.897 & 0.918 & 0.920 & 0.940 & 0.942 & \underline{0.943} & 0.942 & \textbf{0.945} \\
Item & theme: alternative & AUROC & 0.891 & 0.859 & 0.922 & 0.887 & 0.903 & 0.905 & 0.930 & \textbf{0.935} & 0.930 & 0.932 & \underline{0.934} \\
\rowcolor{baselinestripe}
Item & theme: streetwear & AUROC & 0.907 & 0.888 & 0.935 & 0.905 & 0.925 & 0.928 & 0.943 & \underline{0.947} & 0.943 & 0.944 & \textbf{0.948} \\
Item & theme: Y2K / retro & AUROC & 0.829 & 0.816 & 0.854 & 0.806 & 0.827 & 0.839 & 0.870 & \textbf{0.876} & 0.870 & 0.873 & \underline{0.875} \\
\rowcolor{baselinestripe}
Item & theme: gothic & AUROC & 0.911 & 0.860 & 0.935 & 0.909 & 0.920 & 0.922 & \underline{0.940} & 0.939 & 0.939 & 0.940 & \textbf{0.943} \\
Item & theme: pastel & AUROC & 0.957 & 0.915 & 0.964 & 0.954 & 0.958 & 0.960 & 0.965 & \underline{0.966} & 0.963 & 0.964 & \textbf{0.968} \\
\rowcolor{baselinestripe}
Item & theme: animal & AUROC & 0.962 & 0.946 & 0.976 & 0.955 & 0.966 & 0.967 & 0.981 & 0.981 & \underline{0.982} & 0.981 & \textbf{0.984} \\
Item & style: cartoonish & AUROC & 0.864 & 0.816 & 0.880 & 0.867 & 0.879 & 0.876 & 0.887 & 0.888 & 0.884 & \underline{0.888} & \textbf{0.897} \\
\rowcolor{baselinestripe}
Item & style: minimalist & AUROC & 0.895 & 0.781 & 0.895 & 0.893 & 0.899 & 0.901 & \underline{0.905} & 0.905 & 0.903 & 0.904 & \textbf{0.910} \\
Item & style: realistic & AUROC & 0.837 & 0.779 & 0.857 & 0.854 & 0.861 & 0.866 & 0.872 & 0.875 & \underline{0.876} & 0.874 & \textbf{0.881} \\
\rowcolor{baselinestripe}
Item & style: blocky / low-poly & AUROC & 0.896 & 0.797 & 0.909 & 0.901 & 0.910 & 0.914 & 0.912 & 0.917 & 0.918 & \underline{0.921} & \textbf{0.929} \\
Item & style: ornate & AUROC & 0.911 & 0.858 & 0.939 & 0.933 & 0.939 & 0.940 & 0.940 & \underline{0.943} & 0.943 & 0.939 & \textbf{0.950} \\
\rowcolor{baselinestripe}
Item & material: fabric & AUROC & 0.958 & 0.929 & 0.972 & 0.957 & 0.968 & 0.969 & 0.974 & 0.976 & 0.976 & \underline{0.977} & \textbf{0.980} \\
Item & material: metal & AUROC & 0.942 & 0.878 & 0.957 & 0.948 & 0.959 & 0.958 & 0.964 & \underline{0.967} & 0.966 & 0.966 & \textbf{0.969} \\
\rowcolor{baselinestripe}
Item & material: fur / plush & AUROC & 0.945 & 0.915 & 0.962 & 0.943 & 0.954 & 0.961 & 0.970 & 0.972 & 0.972 & \underline{0.973} & \textbf{0.977} \\
Item & material: leather & AUROC & 0.933 & 0.884 & 0.947 & 0.938 & 0.950 & 0.951 & 0.958 & \underline{0.963} & 0.955 & 0.958 & \textbf{0.967} \\
\rowcolor{baselinestripe}
Item & material: glass / crystal & AUROC & 0.917 & 0.864 & 0.941 & 0.936 & 0.944 & 0.951 & 0.957 & \underline{0.960} & 0.950 & 0.954 & \textbf{0.965} \\
Item & title sensitive & AUROC & 0.932 & 0.966 & \underline{0.986} & 0.899 & 0.910 & 0.936 & \textbf{0.989} & 0.978 & 0.971 & 0.985 & 0.979 \\
\rowcolor{baselinestripe}
Item & title severity (4 levels) & QWK & --- & 0.602 & 0.697 & 0.500 & 0.521 & 0.598 & 0.739 & \underline{0.740} & \textbf{0.750} & 0.701 & 0.733 \\
Item & title action (4-way) & M-F1 & --- & \textbf{0.495} & 0.422 & 0.385 & 0.392 & 0.398 & 0.432 & 0.438 & \underline{0.439} & 0.433 & 0.438 \\
\rowcolor{baselinestripe}
Item & title: politics & AUROC & 0.844 & 0.956 & 0.964 & 0.891 & 0.898 & 0.944 & \textbf{0.990} & \underline{0.968} & 0.961 & 0.953 & 0.960 \\
Item & title: geopolitical & AUROC & 0.991 & 0.997 & 0.999 & 0.904 & 0.869 & 0.914 & 1.000 & \underline{1.000} & 1.000 & 0.998 & \textbf{1.000} \\
\rowcolor{baselinestripe}
Item & title: religion/ethnicity & AUROC & 0.972 & 0.993 & 0.991 & 0.947 & 0.952 & 0.977 & \underline{0.994} & \textbf{0.998} & 0.968 & 0.993 & 0.991 \\
Item & title: military/law & AUROC & 0.998 & 0.999 & 0.999 & 0.996 & 0.995 & 0.996 & 0.998 & \underline{1.000} & 1.000 & 0.999 & \textbf{1.000} \\
\rowcolor{baselinestripe}
Item & title: country or flag & AUROC & 0.999 & 1.000 & \textbf{1.000} & 0.999 & 0.999 & 0.998 & \underline{1.000} & 1.000 & 1.000 & 1.000 & 1.000 \\
Item & title: benign cultural & AUROC & 0.842 & 0.930 & 0.943 & 0.822 & 0.840 & 0.861 & \underline{0.965} & \textbf{0.967} & 0.943 & 0.941 & 0.963 \\
\rowcolor{baselinestripe}
Item & title: benign sports & AUROC & 0.880 & 0.988 & 0.992 & 0.933 & 0.942 & 0.942 & 0.988 & \underline{0.998} & 0.996 & 0.985 & \textbf{0.999} \\
\addlinespace[1pt]
\cmidrule{1-14}
\addlinespace[1pt]
Look & style gender (3-way) & Acc. & 0.923 & --- & 0.964 & 0.957 & 0.964 & 0.963 & 0.964 & \textbf{0.969} & 0.967 & \underline{0.967} & 0.966 \\
\rowcolor{baselinestripe}
Look & keep out of curated lists & AUROC & 0.792 & --- & 0.809 & 0.812 & 0.836 & 0.837 & \underline{0.895} & \textbf{0.908} & 0.877 & 0.881 & 0.883 \\
Look & filter reason (6-way) & Acc. & 0.647 & --- & 0.843 & 0.842 & 0.855 & 0.854 & \underline{0.881} & \textbf{0.889} & 0.875 & 0.878 & 0.874 \\
\rowcolor{baselinestripe}
Look & warning (6-way) & M-F1 & --- & --- & \underline{0.246} & 0.240 & 0.241 & \textbf{0.262} & 0.166 & 0.204 & 0.166 & 0.166 & 0.166 \\
Look & creativity (1--5) & $\rho$ & 0.453 & --- & 0.519 & 0.501 & 0.534 & 0.552 & \underline{0.673} & \textbf{0.704} & 0.619 & 0.633 & 0.609 \\
\rowcolor{baselinestripe}
Look & visual appeal (1--5) & $\rho$ & 0.443 & --- & 0.498 & 0.483 & 0.531 & 0.546 & \underline{0.692} & \textbf{0.725} & 0.624 & 0.636 & 0.625 \\
Look & consistency (1--5) & $\rho$ & 0.399 & --- & 0.484 & 0.454 & 0.510 & 0.519 & \underline{0.672} & \textbf{0.714} & 0.604 & 0.622 & 0.604 \\
\bottomrule
\end{tabular*}
\caption{Every supervised baseline on every item and look question. \textbf{Sim.}/\textbf{TE}/\textbf{VE}: simple, text-embedding and vision-language-embedding probes; \textbf{9B}$^\ast$: LoRA with head LR $5{\times}10^{-5}$; \textbf{F+}: adapted \flash{}. Best is \textbf{bold}, second \underline{underlined}.}
\label{tab:baselines-questions}
\end{table*}

\begin{table*}[p]
\centering
\footnotesize
\setlength{\tabcolsep}{2pt}
\renewcommand{\arraystretch}{1.14}
\begin{tabular*}{\textwidth}{@{\extracolsep{\fill}}@{}lrrrrrrrrrrrr@{}}
\toprule
&& \multicolumn{6}{c}{\textbf{Linear probing}} & \multicolumn{2}{c}{\textbf{\shortstack{Full\\fine-tuning}}} & \multicolumn{2}{c}{\textbf{LoRA}} & \multicolumn{1}{c}{\textbf{Ref.}} \\
\cmidrule(lr){3-8} \cmidrule(lr){9-10} \cmidrule(lr){11-12} \cmidrule(lr){13-13}
\textbf{Question} & \textbf{Met.} & \textbf{Sim.} & \textbf{TE} & \textbf{VE} & \textbf{0.8B} & \textbf{2B} & \textbf{9B} & \textbf{0.8B} & \textbf{2B} & \textbf{9B} & \textbf{9B$^\ast$} & \textbf{F+} \\
\midrule
search intent (3-way) & Acc. & 0.577 & 0.723 & 0.743 & 0.744 & 0.749 & 0.772 & 0.775 & 0.784 & \textbf{0.801} & \underline{0.800} & 0.796 \\
\rowcolor{baselinestripe}
top category (11-way) & Acc. & 0.446 & 0.658 & 0.679 & 0.653 & 0.662 & 0.697 & 0.708 & 0.726 & 0.731 & \underline{0.734} & \textbf{0.738} \\
language (12-way) & Acc. & 0.442 & 0.930 & 0.952 & 0.944 & 0.953 & 0.964 & 0.961 & 0.967 & \textbf{0.974} & 0.973 & \underline{0.974} \\
\rowcolor{baselinestripe}
hair accessories & AUROC & 0.786 & 0.853 & 0.879 & 0.843 & 0.860 & 0.894 & 0.905 & 0.914 & \underline{0.920} & 0.917 & \textbf{0.921} \\
classic heads & AUROC & 0.682 & 0.944 & 0.975 & 0.950 & 0.958 & 0.974 & \underline{0.979} & 0.978 & \textbf{0.982} & 0.979 & 0.972 \\
\rowcolor{baselinestripe}
classic faces & AUROC & 0.715 & 0.961 & 0.959 & 0.945 & 0.954 & \underline{0.981} & 0.962 & 0.975 & \textbf{0.984} & 0.960 & 0.976 \\
full bodies & AUROC & 0.836 & 0.911 & 0.926 & 0.907 & 0.914 & 0.932 & 0.934 & 0.940 & \textbf{0.947} & \underline{0.943} & 0.939 \\
\rowcolor{baselinestripe}
full masks & AUROC & 0.677 & 0.834 & 0.867 & 0.833 & 0.852 & 0.887 & 0.887 & \underline{0.892} & 0.890 & 0.886 & \textbf{0.903} \\
dynamic heads & AUROC & 0.825 & 0.907 & 0.932 & 0.909 & 0.913 & 0.937 & 0.944 & \underline{0.948} & 0.947 & 0.943 & \textbf{0.950} \\
\rowcolor{baselinestripe}
T-shirts & AUROC & 0.877 & 0.948 & 0.959 & 0.937 & 0.946 & 0.967 & 0.973 & \textbf{0.978} & 0.976 & 0.971 & \underline{0.977} \\
shirts & AUROC & 0.862 & 0.933 & 0.952 & 0.933 & 0.939 & 0.959 & 0.969 & \textbf{0.974} & 0.972 & 0.970 & \underline{0.973} \\
\rowcolor{baselinestripe}
sweaters & AUROC & 0.877 & 0.944 & 0.960 & 0.939 & 0.958 & 0.968 & 0.971 & \underline{0.979} & 0.973 & 0.972 & \textbf{0.980} \\
jackets & AUROC & 0.843 & 0.910 & 0.926 & 0.899 & 0.913 & 0.941 & 0.943 & \underline{0.950} & 0.948 & 0.938 & \textbf{0.957} \\
\rowcolor{baselinestripe}
pants & AUROC & 0.855 & 0.931 & 0.952 & 0.925 & 0.939 & 0.957 & 0.962 & \underline{0.969} & \textbf{0.970} & 0.968 & 0.966 \\
dresses / skirts & AUROC & 0.864 & 0.947 & 0.958 & 0.933 & 0.946 & 0.964 & 0.966 & \textbf{0.976} & 0.971 & 0.972 & \underline{0.973} \\
\rowcolor{baselinestripe}
shorts & AUROC & 0.884 & 0.948 & 0.967 & 0.948 & 0.957 & 0.965 & 0.973 & \textbf{0.980} & 0.975 & 0.972 & \underline{0.978} \\
classic shirts & AUROC & 0.799 & 0.923 & 0.973 & 0.945 & 0.963 & \underline{0.980} & 0.978 & \textbf{0.988} & 0.960 & 0.970 & 0.978 \\
\rowcolor{baselinestripe}
classic T-shirts & AUROC & 0.739 & 0.933 & 0.952 & 0.929 & 0.961 & 0.979 & 0.978 & \textbf{0.985} & \underline{0.982} & 0.975 & 0.963 \\
classic pants & AUROC & 0.798 & 0.971 & 0.985 & 0.942 & 0.937 & 0.978 & \underline{0.987} & \textbf{0.991} & 0.957 & 0.931 & 0.943 \\
\rowcolor{baselinestripe}
shoes & AUROC & 0.860 & 0.946 & 0.969 & 0.951 & 0.948 & 0.963 & 0.973 & \underline{0.980} & \textbf{0.981} & 0.978 & 0.976 \\
bodysuits & AUROC & 0.767 & 0.902 & 0.935 & 0.910 & 0.910 & 0.952 & 0.958 & \underline{0.965} & 0.955 & 0.946 & \textbf{0.965} \\
\rowcolor{baselinestripe}
head accessories & AUROC & 0.708 & 0.788 & 0.826 & 0.794 & 0.804 & 0.842 & 0.851 & 0.867 & \underline{0.876} & 0.875 & \textbf{0.876} \\
face accessories & AUROC & 0.701 & 0.793 & 0.830 & 0.791 & 0.812 & 0.845 & 0.854 & 0.871 & \underline{0.879} & 0.877 & \textbf{0.879} \\
\rowcolor{baselinestripe}
neck accessories & AUROC & 0.700 & 0.793 & 0.832 & 0.776 & 0.803 & 0.848 & 0.843 & 0.866 & \underline{0.883} & 0.872 & \textbf{0.883} \\
shoulder accessories & AUROC & 0.695 & 0.790 & 0.821 & 0.785 & 0.794 & 0.835 & 0.843 & 0.860 & \underline{0.865} & 0.861 & \textbf{0.870} \\
\rowcolor{baselinestripe}
front accessories & AUROC & 0.692 & 0.775 & 0.810 & 0.749 & 0.777 & 0.816 & 0.828 & 0.854 & \textbf{0.859} & 0.853 & \underline{0.856} \\
back accessories & AUROC & 0.703 & 0.806 & 0.834 & 0.796 & 0.807 & 0.848 & 0.851 & 0.869 & \textbf{0.881} & 0.879 & \underline{0.881} \\
\rowcolor{baselinestripe}
waist accessories & AUROC & 0.707 & 0.796 & 0.836 & 0.781 & 0.806 & 0.844 & 0.860 & 0.872 & \textbf{0.879} & 0.875 & \underline{0.879} \\
gear & AUROC & 0.794 & 0.919 & 0.962 & 0.912 & 0.948 & 0.956 & 0.967 & 0.965 & \textbf{0.973} & 0.970 & \underline{0.972} \\
\rowcolor{baselinestripe}
emotes & AUROC & 0.770 & 0.900 & 0.917 & 0.889 & 0.901 & 0.915 & 0.929 & 0.942 & 0.943 & \underline{0.943} & \textbf{0.951} \\
eye makeup & AUROC & 0.829 & 0.960 & 0.970 & 0.901 & 0.935 & 0.986 & 0.954 & 0.984 & \textbf{0.995} & \underline{0.989} & 0.988 \\
\rowcolor{baselinestripe}
face makeup & AUROC & 0.821 & 0.957 & 0.963 & 0.925 & 0.956 & 0.973 & 0.951 & 0.978 & 0.974 & \textbf{0.984} & \underline{0.982} \\
lip makeup & AUROC & 0.735 & 0.966 & 0.985 & 0.927 & 0.966 & 0.988 & 0.933 & 0.989 & \underline{0.997} & 0.992 & \textbf{0.997} \\
\rowcolor{baselinestripe}
eyelashes & AUROC & 0.864 & 0.986 & \underline{0.993} & 0.969 & 0.992 & 0.971 & 0.987 & \textbf{0.995} & 0.988 & 0.987 & 0.973 \\
eyebrows & AUROC & 0.748 & 0.968 & 0.972 & 0.859 & 0.978 & 0.988 & 0.979 & \underline{0.997} & 0.995 & 0.968 & \textbf{0.999} \\
\rowcolor{baselinestripe}
animation bundles & AUROC & 0.763 & 0.948 & 0.964 & 0.946 & 0.932 & 0.973 & 0.960 & \textbf{0.981} & \underline{0.978} & 0.956 & 0.971 \\
character flag & AUROC & 0.760 & 0.907 & 0.944 & 0.917 & 0.937 & 0.962 & 0.953 & 0.968 & \underline{0.973} & 0.972 & \textbf{0.975} \\
\rowcolor{baselinestripe}
creator-query flag & AUROC & 0.627 & 0.817 & 0.840 & 0.837 & 0.859 & 0.883 & 0.879 & 0.897 & \textbf{0.907} & 0.898 & \underline{0.899} \\
price-constraint flag & AUROC & 0.939 & 0.996 & 0.996 & 0.995 & 0.999 & 0.999 & 0.996 & \underline{0.999} & \textbf{0.999} & 0.999 & 0.998 \\
\rowcolor{baselinestripe}
color flag & AUROC & 0.782 & 0.888 & 0.918 & 0.896 & 0.902 & 0.934 & 0.932 & 0.943 & \underline{0.955} & 0.953 & \textbf{0.957} \\
style flag & AUROC & 0.717 & 0.826 & 0.863 & 0.841 & 0.860 & 0.893 & 0.889 & 0.908 & \underline{0.920} & 0.917 & \textbf{0.924} \\
\rowcolor{baselinestripe}
negative-constraint flag & AUROC & 0.946 & 0.997 & 0.996 & 0.928 & \textbf{0.998} & 0.989 & 0.998 & \underline{0.998} & 0.996 & 0.844 & 0.997 \\
misspelling flag & AUROC & 0.606 & 0.804 & 0.851 & 0.881 & 0.891 & 0.930 & 0.914 & 0.930 & 0.946 & \underline{0.948} & \textbf{0.949} \\
\rowcolor{baselinestripe}
free-intent flag & AUROC & 0.922 & 0.980 & 0.984 & 0.978 & 0.974 & 0.983 & \underline{0.987} & 0.985 & 0.982 & 0.979 & \textbf{0.988} \\
\bottomrule
\end{tabular*}
\caption{Query results continuing Table~\ref{tab:baselines-questions}; columns as there.}
\end{table*}

\end{document}